%% file: main.tex
\documentclass[10pt,twocolumn,letterpaper]{article}

\usepackage[pagenumbers]{cvpr}

\input{preamble}

\definecolor{cvprblue}{rgb}{0.21,0.49,0.74}
\usepackage[pagebackref,breaklinks,colorlinks,allcolors=cvprblue]{hyperref}
\input{supp_common}

\def\confName{CVPR}
\def\confYear{2027}

\title{Adversarial-Only Super-Resolution Can Be Faithful to the Input}

\author{Dong-Wook Kim \qquad Seung-Won Jung\textsuperscript{*}\\
Department of Electrical Engineering\\
Korea University\\
{\tt\small \{kimdongwook, swjung83\}@korea.ac.kr}
}

\newcommand{\teaserlabel}[1]{\makebox[0.19632\linewidth]{\fontfamily{phv}\fontsize{9}{10}\selectfont #1}}
\newcommand{\collabel}[2]{\makebox[#1\linewidth]{\fontfamily{phv}\fontsize{9}{10}\selectfont #2}}
\newcommand{\csep}{\hfill\textcolor{black!40}{\vrule width 0.4pt height 7.4pt depth 2.6pt}\hfill}
\newcommand{\figfourline}[1]{\makebox[0pt][l]{\hspace*{\dimexpr#1\linewidth-0.2pt\relax}\textcolor{black!40}{\vrule width 0.4pt height 0.74856\linewidth depth 2pt}}}
\newcommand{\cmpcol}[1]{\collabel{0.13088}{#1}}

\begin{document}

\twocolumn[{\renewcommand\twocolumn[1][]{#1}\maketitle
\centering
\teaserlabel{}\hfill\teaserlabel{L1 only}\hfill\teaserlabel{L1 + GAN}\hfill\teaserlabel{L1 + perceptual + GAN}\hfill\teaserlabel{GAN only (ours)}\par\vspace{2pt}
\includegraphics[width=\linewidth]{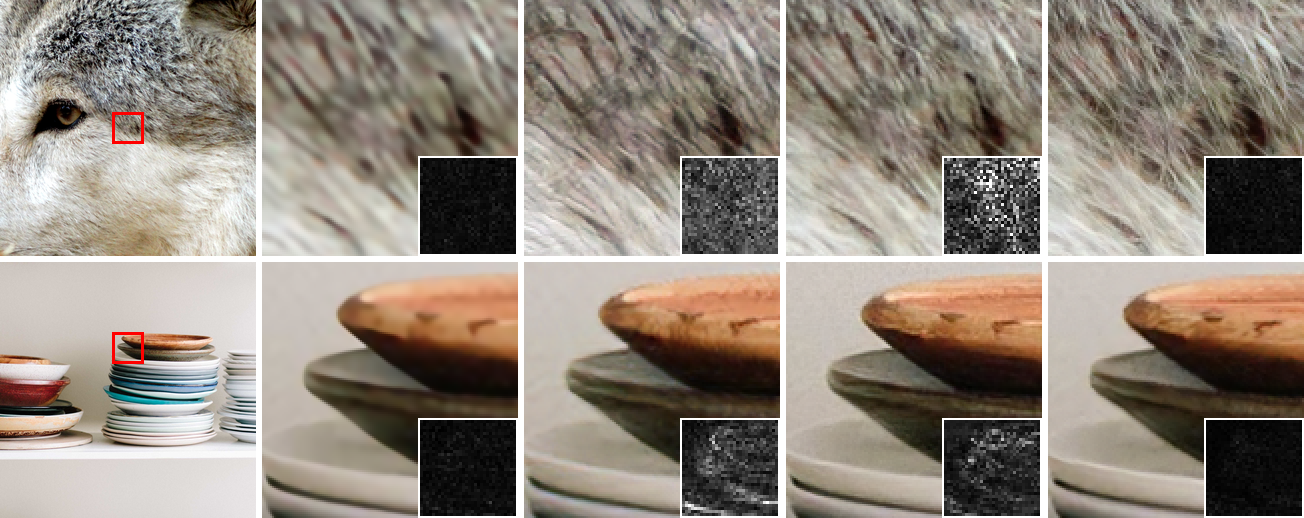}
\captionof{figure}{$4\times$ super-resolution (SR) of low-resolution (LR) DIV2K validation images. The crops were chosen where all four recipes have LR-PSNR (consistency with the input) and LPIPS near their validation-set medians. The red box in the image on the left is enlarged twice in the other columns. Each inset (bottom right) shows the difference between the output downscaled by 4 and the input LR, multiplied by 40; darker means more consistent with the input. In the two columns that add a generative adversarial network (GAN) to L1, the inset is brighter than in the L1-only column. The output of our generator, trained with the adversarial loss alone, is as consistent with the input as the L1-only output, yet the strands of fur and the grain of the bowl are vivid, as in the column that uses the perceptual loss.}\label{fig:teaser}
\vspace{1.5em}
}]
{\renewcommand{\thefootnote}{\fnsymbol{footnote}}\footnotetext[1]{Corresponding author.}}
{\let\thefootnote\relax\footnotetext{This work has been submitted to the IEEE for possible publication. Copyright may be transferred without notice, after which this version may no longer be accessible.}}

\begin{abstract}
In unconditional generation, generative adversarial networks (GANs) are trained with the adversarial loss alone. In tasks with a ground-truth image such as super-resolution (SR), however, L1 has been relied on for faithfulness to the input and the perceptual loss for perceptual quality, with the adversarial loss as an auxiliary term that adds realism. Indeed, when we remove the L1 and perceptual losses from an ESRGAN-style recipe, leaving only the adversarial loss, the output values of the generator (G) blow up and training diverges. In our experiments, this divergence is not a limitation of the adversarial loss: it occurs when the discriminator (D) cannot see G's output magnitude and nothing else constrains it. Since normalization erases feature magnitude, a D with normalization in its body, like that of ESRGAN, is insensitive to G's output magnitude. With L1 or the perceptual loss, the output does not grow even with the same D, so this problem stays masked behind them. When we let D see G's output magnitude, or constrain the output on the G side, models for four $64\times64$ tasks (unconditional generation, SR, semantic image synthesis, and inpainting) are trained with the adversarial loss alone without diverging. In SR, we let D also see the low-resolution (LR) input and leave it to D to keep the output consistent with it. In $4\times$ natural-image SR trained on $256\times256$ crops, a G trained in this way with the adversarial loss alone is as consistent with the input as one trained with L1 alone. Its perceptual quality metrics still fall short of those of the ESRGAN-style recipe, which uses the perceptual loss, but are far better than those of the L1-only recipe.
\end{abstract}

\section{Introduction}
\label{sec:intro}

Generative adversarial networks (GANs)~\cite{gan} are trained with the adversarial loss alone in unconditional and class-conditional generation~\cite{stylegan2,r3gan,biggan}. Some work on inpainting and semantic image synthesis also trains without auxiliary losses~\cite{comodgan,oasis}, but this has not been thought to hold for super-resolution (SR). SRGAN combined an adversarial loss with a perceptual loss, a distance between ImageNet-pretrained VGG features~\cite{srgan}; ESRGAN and Real-ESRGAN added L1~\cite{esrgan,realesrgan}. In this combination, L1 is credited with faithfulness to the input and the perceptual loss with perceptual quality; the adversarial loss is seen as an auxiliary term adding realism on top. pix2pix~\cite{pix2pix} left high-frequency realism to the discriminator and low-frequency correctness to L1. A recent study also states that training an SR GAN adversarially from scratch produces artifacts, so L1 pretraining is essential~\cite{diffbeatgan}.

Indeed, in $256\times256$ SR based on the ESRGAN-style recipe, when we removed L1, the perceptual loss, and L1 pretraining, leaving only the adversarial loss, the output values of the generator (G) grew far beyond the pixel range of real images and training diverged, even though we let the discriminator (D) also see the low-resolution (LR) input (\cref{tab:sr256}). Here, adversarial-only training means that G is trained from D's judgment alone, with no L1, perceptual, or feature-matching loss and no pretraining with them. The R1 and R2 penalties~\cite{r1} on D regularize D and do not guide G directly. This paper does not aim to propose a better SR GAN. We ask one question: can models for tasks with a ground-truth image, SR in particular, be trained with the adversarial loss alone, as in unconditional generation?

In our experiments, this divergence was not a limitation of the adversarial loss. It occurred when D could not see G's output magnitude and nothing else constrained it. The discriminators of SRGAN and ESRGAN have batch normalization (BN)~\cite{batchnorm} in their body, and a normalization that divides features by their standard deviation (std) erases their magnitude. Indeed, when we scaled up G's output and fed it to D at initialization, the judgment of a D with normalization in its body barely changed (\cref{fig:runaway}). With the same D, adding just L1 or just the perceptual loss brought the output values down to the magnitude of real images. This is why the problem did not surface while such losses were in use. When we let D see G's output magnitude, adversarial-only training succeeded on four $64\times64$ tasks: unconditional generation, SR, semantic image synthesis, and inpainting (\cref{fig:four}, \cref{tab:four}). Even when D could not see the magnitude, training succeeded when the output was constrained on the G side, by dividing the values G produces by a constant or bounding them (\cref{tab:why}, \cref{tab:four}). BN did not have to be removed entirely: adversarial-only training also succeeded with a D that has BN after its last convolution and passes on the unnormalized features as well (\cref{tab:why}).

Once losses that measure the distance to the ground truth, such as L1 and the perceptual loss, are removed, something else must also take over keeping the output consistent with the input. We gave this job to D by letting it also see the input LR. In $64\times64$ SR, when D did not see the LR, LR-PSNR~\cite{srflow}, the peak signal-to-noise ratio (PSNR) between the input LR and the output downscaled by 4 in the same way as the training LR, was only slightly higher than that of the LR simply upscaled, and it rose sharply when D saw the LR. In our $256\times256$ SR setup, too, consistency with the input dropped sharply when D was not given the LR (\cref{fig:cond}). For generating photos from labels, pix2pix~\cite{pix2pix} also reported that when trained without L1, G produces nearly the same image for any input if D does not see the input; pix2pix kept L1, noting that L1 helps the output follow the input. We used neither L1 nor a loss that compares the downscaled output with the input; we let D also see the LR and measured how consistent with the input the output became. LR-PSNR was used only for evaluation.

For bicubic $4\times$ natural-image SR trained on $256\times256$ crops, we compared with the ESRGAN-style recipe using the same G and data. Our D has no normalization in its body, is also given the input LR for some images, and outputs one more score from how spread out the features are within a batch (\cref{sec:tasks}). A G trained in this way with the adversarial loss alone was as faithful to the input as one trained with L1 alone. That is, its downscaled output was as consistent with the input LR as the L1-only G's; its PSNR against the ground-truth high-resolution (HR) image was lower. Its perceptual quality metrics still fell short of those of the ESRGAN-style recipe, which uses the perceptual loss, but were far better than those of L1 only and better than those of L1 + GAN (\cref{fig:teaser}, \cref{tab:sr256}, \cref{fig:sr256}).

For face SR, adversarial-only training has already been reported. GCFSR~\cite{gcfsr} designed a new G for face SR and trained $4\times$ and $8\times$ SR with the adversarial loss alone, without a GAN prior, leaving whether it works on general images to future work. We did the opposite: without designing a new G, we changed D for the same G and showed that training then succeeded or failed depending on D.

The scope of our verification is four tasks on $64\times64$ FFHQ~\cite{ffhq} and bicubic $4\times$ SR of natural images~\cite{div2k}. We trained a separate model for each task, and verified natural-image SR with ESRGAN's G built from residual-in-residual dense blocks (RRDBs)~\cite{esrgan} and a U-Net G. These results show that SR faithful to the input can be trained with the adversarial loss alone.

\section{A discriminator insensitive to the magnitude of G's output}
\label{sec:why}

\begin{figure*}[t]
  \centering
  \includegraphics[width=\linewidth]{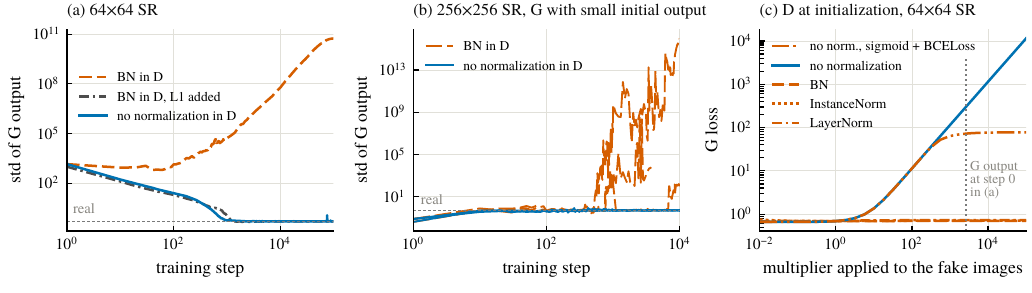}
  \caption{G's output values and D's response to the magnitude of the output. (a), (b) Standard deviation (std) of the output values that G produces during training, which are fed to D as they are. (a) Three $64\times64$ SR runs that differ only in D's normalization and L1, except that only the L1 run uses a different seed. (b) $256\times256$ SR trained with an RRDB-based G, whose initial output is small: runs with and without BN in the body of D, three seeds each. (c) G loss when the same fake images, multiplied by a constant, are fed to the D of $64\times64$ SR at initialization. At a multiplier of 1, their standard deviation is 0.54, the same as that of real images, so the multiplier is the magnitude relative to real images. For the binary cross-entropy loss (BCELoss) curve, the score of the D without normalization is passed through a sigmoid and BCELoss is computed as a separate step. The vertical dotted line marks the multiplier (about 2{,}600) at which the standard deviation of these fake images equals that of G's output at the start of training in (a).}
  \label{fig:runaway}
\end{figure*}

\input{tables/tab_why}

To examine the $256\times256$ divergence described in the introduction, we checked whether the same happens in $64\times64$ SR, where images are small and training is fast. D reduces the image to $4\times4$ in four stages of $3\times3$ convolution and average pooling, and outputs a score with one linear layer. With the four convolutions named conv1 to conv4, the D in this experiment, like ESRGAN's D~\cite{esrgan}, has BN~\cite{batchnorm} after conv2, conv3, and conv4, i.e., in its body; only the first convolution has none. G was trained with the adversarial loss alone. When we measured the standard deviation of the pixel values G outputs during training, the images did not degrade gradually; the numbers themselves were outside the range of real images and kept growing (\cref{fig:runaway}(a)). The standard deviation of real images is about 0.5, whereas that of G's output started at about 1{,}400 and reached 54 billion at 100k steps. Nor did this happen only with a G whose initial output is large. In $256\times256$ SR trained with an RRDB-based G, whose initial output is small, the output values of all three runs with BN in the body of D reached the magnitude of real images and then, within 1{,}000 steps, blew up past it, while the three runs with only BN removed stayed at the magnitude of real images (\cref{fig:runaway}(b)).

Why did D not stop the output from growing like this? A D with BN in its body, as in SRGAN, ESRGAN, and pix2pix~\cite{srgan,esrgan,pix2pix}, divides its features by their standard deviation over the batch. When real and fake images are fed to D separately, as in the ESRGAN training code and in ours, the features of fake images are divided by the standard deviation of a batch of fake images only. Thus, if G's output becomes a hundred times larger, so does the standard deviation of the features, and after the division the values are almost the same as before. The original BN paper describes this property for scaled-up layer weights~\cite{batchnorm}. Indeed, when we fed the same fake images multiplied by a constant to D at initialization, the G loss with the D that has BN in its body stayed almost the same as the multiplier went from 0.01 to 100{,}000 (\cref{fig:runaway}(c)). Without normalization, it grew almost in proportion to the multiplier at large multipliers. A D with BN in its body is thus insensitive to G's output magnitude. Even when real and fake images were fed together in one batch, the G loss stayed essentially the same, going from 0.69 to 0.68 as the multiplier went from 1 to 100{,}000. This is because fake images far larger in value than real ones set the batch's standard deviation. While the output values blew up, D's loss stayed near 0, but this only means that D tells real from fake, not that it responds to the output magnitude. The multiplier measurements were made on D at initialization; we did not establish why the output values keep growing during training.

The problem was not limited to BN. \Cref{tab:why} varies D and what constrains the output; it can be read with two questions in mind. Does D at initialization respond to G's output magnitude? And does something else constrain the output, such as L1 or the perceptual loss, or dividing or bounding the values G produces (the second group in \cref{tab:why})? Training diverged when D did not respond to magnitude changes near G's initial output and nothing (no such loss, division, or bound) constrained the output. This was the case with a D that has InstanceNorm~\cite{instancenorm} or LayerNorm~\cite{layernorm} after conv4 instead of BN, and with a D trained with R1 and R2. It was also the case without normalization when the score was passed through a sigmoid before a separate BCELoss. As a formula, this is the same as softplus, but when the sigmoid is computed first, its value saturates to 0 or 1 for images with a large score difference, and the gradient vanishes (\cref{fig:runaway}(c)). Conversely, in every case where D responded to the output magnitude or at least one thing constrained the output, training succeeded. It also succeeded with a D that has BN after conv4 but also passes on the unnormalized features ($[x, \mathrm{BN}(x)]$), with an SR FID of 7.81. For this D at initialization, multiplying the same fake images by 1{,}000 raised the G loss from 0.69 to 16.44, whereas with two copies of $\mathrm{BN}(x)$ concatenated ($[\mathrm{BN}(x), \mathrm{BN}(x)]$) it stayed at 0.68.

How, then, has ESRGAN trained well all along with a D that has BN in its body? ESRGAN also uses L1. The row of \cref{tab:why} with BN in the body of D and L1 uses the same D and G as the run whose output blew up in \cref{fig:runaway}(a), with only L1 added to G's loss at ESRGAN's L1-to-GAN ratio. It has no perceptual loss and no L1 pretraining. In this run, the output values came down to the magnitude of real images early in training (the L1 curve in \cref{fig:runaway}(a)). Because L1 pulls every pixel toward the ground truth, the output was constrained even though D was insensitive to its magnitude. The perceptual loss that SRGAN used in place of MSE~\cite{srgan} also measures the distance to the ground truth, and with the same D and G, adding it alone instead of L1 also brought the output values down to the magnitude of real images (\cref{tab:why}). Next, we use no such loss and either let D see the output magnitude or constrain the output on the G side.

\section{Adversarial-only training succeeded on four tasks}
\label{sec:tasks}

\begin{figure*}[t]
  \centering
  \includegraphics[width=\linewidth]{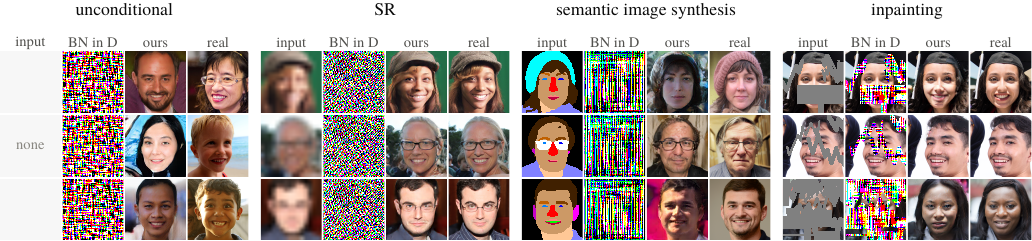}
  \caption{Outputs of G trained with the adversarial loss alone on the four $64\times64$ tasks. The ``BN in D'' column shows outputs of the first row of \cref{tab:four}, the last ones saved before training was stopped. The ``ours'' column shows outputs of our setup in the same table at 300k steps, and the ``real'' column shows, for the three conditional tasks, the ground truth of each input. We selected three images per task.}
  \label{fig:four}
\end{figure*}

\input{tables/tab_tasks64}

At $64\times64$, we trained models on four tasks using FFHQ~\cite{ffhq} faces. They are unconditional generation, which produces a face from noise $z$ alone; SR, which upscales a bicubically downscaled $16\times16$ image by 4; semantic image synthesis, which draws a face from a facial-part label map; and inpainting, which fills masked regions. We trained a separate model for each task with the same code, changing only how the condition is built and the input channels of G and D. The G for SR adds a residual to the upscaled LR, and the G for inpainting leaves the unmasked regions of the input as they are. G is a U-Net so that it receives the condition in its spatial form, with the modulation of StyleGAN2~\cite{stylegan2} and the residual block of R3GAN~\cite{r3gan} in simplified form (supplementary Sec.~A). The adversarial loss is the relativistic paired loss~\cite{rgan,r3gan}, computed with softplus directly from the scores, and the real image in each pair is a different image, not the ground truth of the condition given to G. In the $64\times64$ experiments, R1 and R2 were not applied except in one row of \cref{tab:why}. Since the $64\times64$ experiments compare configurations of D and G, we measured FID against the training data, as StyleGAN does~\cite{ffhq}. We trained on all 70k FFHQ images and evaluated the exponential moving average of G at 300k steps on 50k of them.

In \cref{tab:four}, the upper group changes D and the lower group changes the G side. When D was made to see G's output magnitude, every configuration we tried was trained without diverging. With BN in the body of D, training diverged on all four tasks (the ``BN in D'' column of \cref{fig:four}), but with normalization removed from D, it succeeded on all four. It also succeeded when that D additionally output a separate score computed from batch statistics (the batch-statistics score), and, in SR, when the minibatch std of ProGAN~\cite{progan} was attached. Training also succeeded when the output magnitude was constrained on the G side. Since G's initial output is thousands of times larger than real images, we divided the values G produces (in SR, the residual added to the upscaled LR) by 5{,}000 throughout training. With the D without normalization, training succeeded on the four tasks with this division alone. With the D that has BN in its body, SR also succeeded with the division alone (\cref{tab:why}), and all four tasks succeeded once the output was further bounded with tanh.

Not diverging did not mean equal quality, and which configuration worked well differed from task to task (\cref{tab:four}). The task with the largest differences was SR. The D with only normalization removed kept the output magnitude under control, but its SR FID was 35.41, far higher than the roughly 10 of most others, and ranged from 29.51 to 39.77 across seeds. Attaching the minibatch std did not improve it much (FID 32.63). When G's output was divided by 5{,}000 with the same D, the SR FID fell below 10, as it did when that D output the batch-statistics score. In unconditional generation, too, the FID of the D with only normalization removed was 15.12 and fell to 10.86 when the batch-statistics score was added. In semantic image synthesis and inpainting, however, adding this score did not help. The configuration with BN in the body of D and a bounded G output had the lowest FID in unconditional generation and the highest in semantic image synthesis.

For $256\times256$ SR, we used, among these, the configuration with the batch-statistics score. Among the configurations in \cref{tab:four}, it had the highest LR-PSNR in SR, and its FID was below 10, as were those of the two configurations that divide G's output. Its FID on the other three tasks was second or third among the four configurations for which training succeeded. However, its label consistency in semantic image synthesis, the degree to which the output follows the input labels, was 94.8\%, the lowest of the four. Hereafter we call this configuration our setup. The batch-statistics score is computed by grouping images, measuring the standard deviation of their last features per channel, and using these values to tell groups of real images from groups of G's outputs. The idea was to use the batch standard deviation as BN does, but to let D see it directly instead of dividing the features by it. As with the per-image score, the relativistic paired loss is applied to this score. Details are in supplementary Sec.~A. We did not examine why the batch-statistics score lowered the SR FID.

\section{Does G follow the input LR?}
\label{sec:cond}

\begin{figure}[!tb]
  \centering
  \collabel{0.2457}{}\hfill\parbox[b]{0.7486\linewidth}{\centering\fontfamily{phv}\fontsize{9}{10}\selectfont Fraction of each batch\\for which D is given the LR}\par
  \collabel{0.2457}{Input LR}\csep\collabel{0.2457}{0\%}\csep\collabel{0.2457}{30\%}\csep\collabel{0.2457}{100\%}\par\vspace{2pt}
  \makebox[\linewidth][l]{\includegraphics[width=\linewidth]{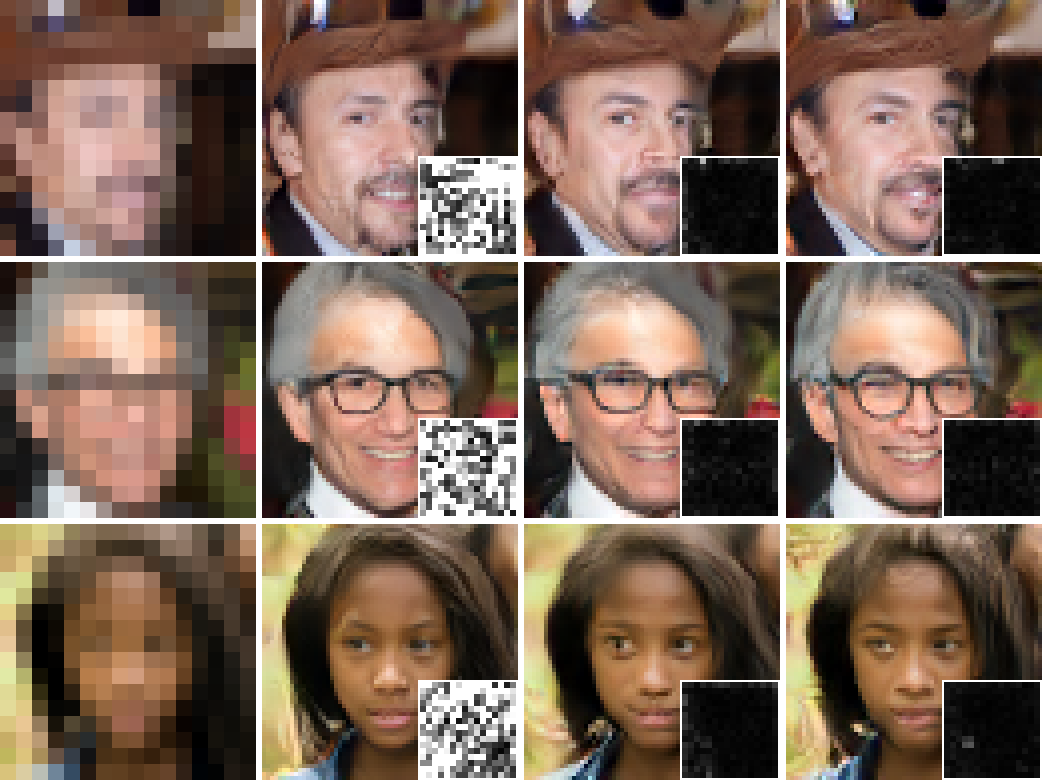}\hspace*{-\linewidth}\figfourline{0.2481}\figfourline{0.4995}\figfourline{0.7510}}\par\vspace{2pt}
  {\fontfamily{phv}\fontsize{9}{10}\selectfont
  \par\vspace{1pt}\hrule height 0.4pt\vspace{1pt}
  \makebox[\linewidth][l]{64\texttimes64 SR, mean of three seeds}\par
  \collabel{0.2457}{LR-PSNR}\csep\collabel{0.2457}{31.21}\csep\collabel{0.2457}{52.85}\csep\collabel{0.2457}{55.61}\par
  \collabel{0.2457}{FID}\csep\collabel{0.2457}{7.47}\csep\collabel{0.2457}{9.82}\csep\collabel{0.2457}{12.17}\par
  \par\vspace{1pt}\hrule height 0.4pt\vspace{1pt}
  \makebox[\linewidth][l]{256\texttimes256 SR, our setup, 300k steps, one seed}\par
  \collabel{0.2457}{LR-PSNR}\csep\collabel{0.2457}{30.58}\csep\collabel{0.2457}{51.07}\csep\collabel{0.2457}{--}\par
  \collabel{0.2457}{FID}\csep\collabel{0.2457}{21.89}\csep\collabel{0.2457}{17.59}\csep\collabel{0.2457}{--}\par
  \vspace{1pt}\hrule height 0.4pt}
  \caption{Outputs of G for $64\times64$ SR from runs that differ only in the fraction of each batch for which D is given the input LR. The other settings are those of the row ``no normalization, $\div$5{,}000'' in \cref{tab:four}. Each inset shows the difference between the output downscaled by 4 and the input LR, multiplied by 40; darker means more consistent with the input. The $256\times256$ rows are measured as in \cref{tab:sr256} for two runs of our setup for $256\times256$ SR (\cref{sec:sr256}), one with this fraction at 0\% and one at 30\%; 100\% was not run.}
  \label{fig:cond}
\end{figure}

That training succeeds does not mean that the output is consistent with the input. If D does not see the input, G can fool D just by producing a realistic face. To see how consistent the output is with the input, we trained $64\times64$ SR runs that differ only in the fraction of images in each batch for which D is given the input LR (0\%, 30\%, or 100\%), with three seeds per fraction. For images where D is given the LR, the upscaled LR is concatenated channel-wise to the image to be judged; for the others, these channels are filled with 0 (supplementary Sec.~A). The other settings follow the row of \cref{tab:four} with ``no normalization'' for D and ``$\div$5{,}000''.

Regardless of this fraction, all three outputs seem at a glance to follow the input (\cref{fig:cond}). This is because G adds a residual to the upscaled LR, so the overall shape and colors of the face follow the input. The differences were in the details and were hard to find by eye. LR-PSNR was 31.21 for the output where D did not see the LR, almost the same as that of the bilinearly upscaled LR (29.83), the base to which G adds its residual. It rose to 52.85 when D saw the LR for 30\% of the images, and to 55.61 for all images. In our setup for $256\times256$ SR, too, LR-PSNR at 0\% was far lower than at 30\%, and fell short even of that of the bicubically upscaled LR (39.72), the reference in \cref{tab:sr256} (\cref{fig:cond}).

At $64\times64$, however, realism moved the other way. FID was 7.47 at 0\%, 9.82 at 30\%, and 12.17 at 100\%. A higher fraction made the output more consistent with the input but FID worse. At 30\%, almost all of the consistency with the input was obtained while FID was in the middle, and LPIPS~\cite{lpips} against the ground truth was the lowest of the three (0.0497 at 0\%, 0.0418 at 30\%, 0.0423 at 100\%). These orderings of LR-PSNR, FID, and LPIPS held for all three seeds. In the two $256\times256$ runs, 0\% was worse in FID as well as in LR-PSNR. All other experiments in which D is given the condition also used this 30\%, without tuning per configuration or task, except the diverged row of \cref{tab:sr256}.

\section{Natural-image SR trained on \texorpdfstring{$256\times256$}{256x256} crops}
\label{sec:sr256}

\input{tables/tab_sr256}

\begin{figure*}[t]
  \centering
  \collabel{0.19632}{}\hfill\cmpcol{Input LR}\hfill\cmpcol{L1 only}\hfill\cmpcol{L1 + GAN}\hfill\cmpcol{\shortstack{L1 + perceptual\\+ GAN}}\hfill\cmpcol{GAN only (ours)}\hfill\cmpcol{Ground truth}\par\vspace{2pt}
  \includegraphics[width=\linewidth]{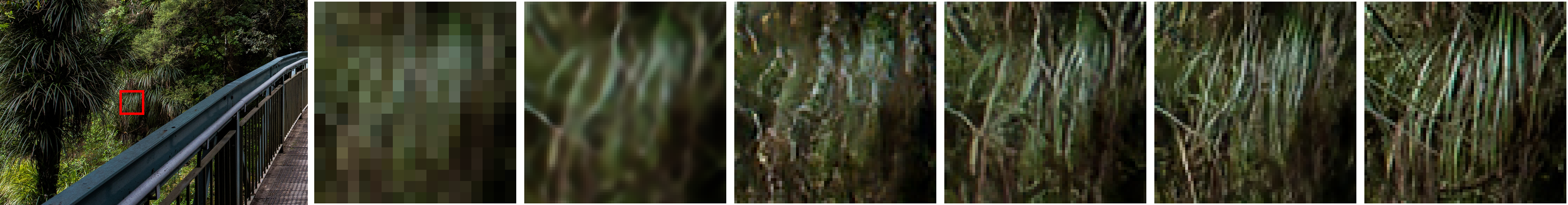}\par\nointerlineskip\vspace{3pt}
  \collabel{0.19632}{}\hfill\cmpcol{}\hfill\cmpcol{LPIPS 0.494}\hfill\cmpcol{LPIPS 0.376}\hfill\cmpcol{LPIPS 0.256}\hfill\cmpcol{LPIPS 0.141}\hfill\cmpcol{}\par\vspace{4pt}
  \includegraphics[width=\linewidth]{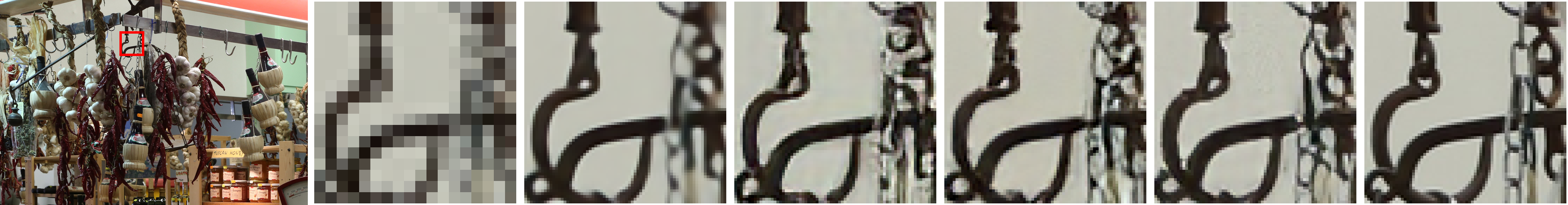}\par\nointerlineskip\vspace{3pt}
  \collabel{0.19632}{}\hfill\cmpcol{}\hfill\cmpcol{LPIPS 0.061}\hfill\cmpcol{LPIPS 0.048}\hfill\cmpcol{LPIPS 0.040}\hfill\cmpcol{LPIPS 0.087}\hfill\cmpcol{}\par\vspace{4pt}
  \includegraphics[width=\linewidth]{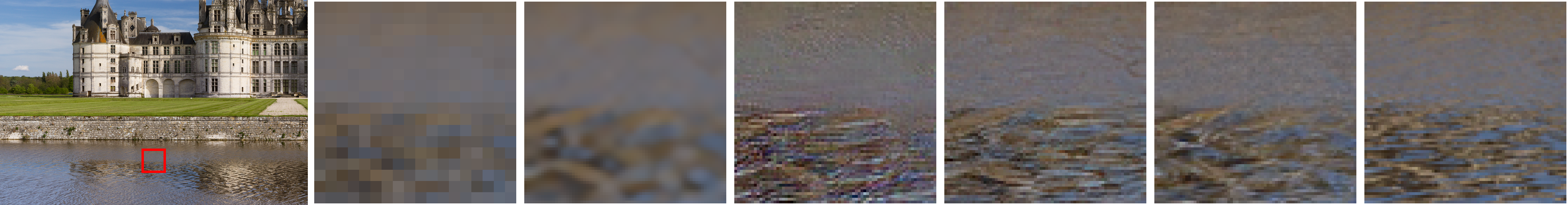}\par\nointerlineskip\vspace{3pt}
  \collabel{0.19632}{}\hfill\cmpcol{}\hfill\cmpcol{LPIPS 0.396}\hfill\cmpcol{LPIPS 0.191}\hfill\cmpcol{LPIPS 0.113}\hfill\cmpcol{LPIPS 0.135}\hfill\cmpcol{}\par
  \caption{$4\times$ SR of DIV2K validation images, with the recipes side by side. The red box in the image on the left is shown enlarged on the right. We selected the regions shown in the three rows: fine grass texture, thin and complex objects, and water ripples, in that order. The number below each output is the LPIPS of that crop; lower is closer to the ground truth. Validation-set averages are in \cref{tab:sr256}.}
  \label{fig:sr256}
\end{figure*}

For $4\times$ SR of natural images, we trained the same G in four ways and compared them. They are L1 only; L1 with a GAN added; the ESRGAN-style recipe~\cite{esrgan}, which further adds the perceptual loss; and our setup, which uses the adversarial loss only. In all four, G (4.47M parameters) stacks six RRDBs, the building block of ESRGAN's G~\cite{esrgan}. The training data are DIV2K~\cite{div2k}, Flickr2K~\cite{flickr2k}, and OST~\cite{ost}, as in ESRGAN, and all four recipes were trained on $256\times256$ crops with the same batch size. G produces a $256\times256$ image from a $64\times64$ LR crop, and D outputs one score for each such $256\times256$ image. This comparison is meant to show how close our setup comes to the ESRGAN-style recipe. As described below, the two differ in several aspects of D and of training at once, so this comparison alone cannot tell what causes the differences. What decides whether training succeeds and how consistent the output is with the input was examined separately, in controlled comparisons that change one thing at a time (\cref{sec:why,sec:tasks,sec:cond}, \cref{fig:runaway}(b), \cref{fig:cond}).

To test many configurations, we used a light D: it has the same form as the $64\times64$ D of \cref{sec:why}, with two more stages for the larger input. We also reduced the D of the ESRGAN-style recipe to the same form, so the two D's have the same number of layers, the same channel widths, and the same receptive field after the last pooling (190 pixels). The D of the ESRGAN-style recipe keeps the BN in its body and the two linear layers at its end as in the original, and is given only the ground-truth HR image or G's output, not the input LR. With no normalization in its body, the D of our setup sees G's output magnitude (\cref{sec:why}), also sees the input LR for 30\% of the images (\cref{sec:cond}), and outputs a separate score computed from batch statistics (\cref{sec:tasks}). In our setup, as a precaution against training becoming unstable as the model and the resolution grow, we also applied R1 and R2 as in R3GAN~\cite{r3gan}, with a strength of 5. The amount of training also differs. The ESRGAN-style recipe was trained for 200k steps, four times the 50k steps that match the ESRGAN training configuration of BasicSR~\cite{basicsr} in the number of pixels seen during training; its FID barely changed between the two, from 10.27 to 9.97, so it is not undertrained. Starting without L1 pretraining, our setup took more steps. Its FID was 17.59 at 300k steps and 14.09 at 1M steps. \Cref{tab:sr256} reports 200k steps for L1 + GAN and the ESRGAN-style recipe and 1M steps for our setup.

The G of our setup was as consistent with the input as the L1-only G. Their LR-PSNRs were 55.35 and 53.64 (\cref{tab:sr256}). L1 + GAN and the ESRGAN-style recipe had 41.26 and 42.75, lower than these two. The D of these two recipes is not given the input LR. Even at 50k steps, earlier than the 200k steps of \cref{tab:sr256}, L1 + GAN had a lower LR-PSNR (48.09) than the L1-only G.

PSNR against the ground truth was highest for the L1-only G (30.55) and nearly the same for our setup and the ESRGAN-style recipe (27.95 and 27.99). Reducing the distance to the ground truth and making the output look like real images cannot both be achieved beyond a certain point~\cite{blau2018}. The perceptual quality metrics of our setup lay between those of the L1-only G and the ESRGAN-style recipe (outputs in \cref{fig:sr256}). They were far better than the L1-only G's: LPIPS~\cite{lpips} dropped from 0.2674 to 0.1459 and FID~\cite{fid} from 30.35 to 14.09. But they fell short of the ESRGAN-style recipe's (LPIPS 0.1155, FID 9.97). Still, our LPIPS, DISTS~\cite{dists}, and FID were all better than those of L1 + GAN. Our setup uses no pretrained model in training; G learned this quality from D's judgment alone.

Adversarial-only training also succeeded when G was replaced with a U-Net. This U-Net uses the G of the $64\times64$ experiments (\cref{sec:tasks}) as its body, followed by two upscaling stages. D is the same as in our setup with the RRDB G. Thus, training also succeeded on natural-image SR with the G and D of the $64\times64$ experiments scaled up. It fell short of our setup with the RRDB G on every metric (\cref{tab:sr256}), but compared with the other recipes trained with the RRDB G, its LR-PSNR was far higher than those of L1 + GAN and the ESRGAN-style recipe, and its LPIPS, DISTS, and FID were better than those of L1 only and L1 + GAN.

\section{Related work}
\label{sec:related}

It has been reported before that normalization in D can harm GAN training~\cite{xiang2017,kurach2019,chain}. R3GAN removed normalization from G and D, arguing that BN is at odds with R1, R2, and the relativistic loss, which assume that each image is processed independently~\cite{r3gan}. In SR as well, the D's of Real-ESRGAN and GCFSR have no BN in their body~\cite{realesrgan,gcfsr}. In our experiments, training also diverged with a D that has InstanceNorm or LayerNorm, which are computed per image (\cref{tab:why}), and such a D was as insensitive to G's output magnitude at initialization as the D with BN (\cref{fig:runaway}(c)).

ProGAN also addressed the problem of values inside G and D growing during training. It held that these values can spiral out of control as the two networks compete, and prevented this by normalizing G's features at each pixel~\cite{progan}. We looked at the D side of this problem. In our experiments, a D with normalization in its body was insensitive to G's output magnitude at initialization (\cref{fig:runaway}(c)).

Some conditional GANs are also trained with the adversarial loss alone, without auxiliary losses. CoModGAN trained inpainting without L1~\cite{comodgan}, and OASIS trained semantic image synthesis with the adversarial loss alone, using a D that predicts the class of each pixel with the labels as ground truth~\cite{oasis}. SR has also been trained without distance losses. PAN and GCFSR trained newly designed G's for face SR without distance losses~\cite{pan,gcfsr}, and null-space learning showed in an ablation that SR with a GAN prior can be trained even without L1, L2, or perceptual losses~\cite{nullspace}. Without distance losses, something else must keep the output consistent with the input. Null-space learning uses G's structure to make the downscaled output equal the input exactly; we assigned this role to D by letting it also see the input LR.

Our D's two design choices also have precedents. Minibatch discrimination~\cite{salimans2016} and the minibatch std~\cite{progan} let D see batch statistics. Both mix these statistics into the per-image score, whereas our setup outputs a separate score computed from them. In some work, D does not always see the condition~\cite{stackganpp,shahbazi2022}. Our design, in which D sees the LR for only 30\% of the images, belongs to this line.

The adversarial loss is still used today to train other generative models. Distilling diffusion models to a few steps~\cite{add,dmd2} and training the autoencoder for latent diffusion~\cite{vqgan,ldm} both involve jointly training a D. By default in their official code, this autoencoder's D has BN in its body and is used with L1 and LPIPS. In our $64\times64$ SR comparisons, training with a D that has BN in its body succeeded once L1 or the perceptual loss was added (\cref{tab:why}). To remove L1 or other losses from such models, or lower their weights, it is worth first checking whether D sees G's output magnitude, or whether something else constrains it.

\section{Limitations and conclusion}
\label{sec:conclusion}

In our experiments, divergence was not a limitation of the adversarial loss: it occurred when D could not see G's output magnitude and nothing else constrained it, and it did not surface while L1 or the perceptual loss was in use. When we let D see the magnitude, or constrained the output on the G side, training succeeded on all four tasks. To our surprise, once D also saw the input LR, a G trained with the adversarial loss alone, without any loss that compares the output with the ground truth pixel by pixel, produced images as consistent with the input as the L1-only G's. The belief that a GAN draws realistic images but needs L1 to follow the input faithfully did not hold in our experiments. Our G's perceptual quality metrics still fell short of those of the ESRGAN-style recipe, which uses an ImageNet-pretrained VGG as a loss, but were far better than those of L1 only and better than those of L1 + GAN.

The G for $256\times256$ SR is the same size as the small model in the official Real-ESRGAN repository~\cite{realesrgan} and is thus smaller than the G of the original ESRGAN (16.70M parameters)~\cite{esrgan}. Whether adversarial-only training does the same with a larger model remains to be seen. We trained on all four tasks only at $64\times64$; at $256\times256$, we trained only on SR, one seed per recipe, mainly with our setup chosen on $64\times64$ SR. At $256\times256$, we did not isolate the effects of the batch-statistics score and of R1 and R2 on training success and quality; we leave this to future work. For SR, we covered only bicubic $4\times$ downscaling, and did not test real-world degradations or other scale factors.

These results may carry over to data where L1 or the perceptual loss is hard to use. Examples are data whose pairs are not exactly aligned, for which pixel-wise losses have been reported to blur the images~\cite{zoomlearn}, and medical and satellite images, for which it is unclear whether an ImageNet-pretrained model is suitable. We have not tested such data.

\section{LLM Usage Statement}
In this work, we used Claude Code (Anthropic) and Codex (OpenAI), each in several versions, throughout the research and the writing. In the research, following our instructions, these tools modified the training code that we had written and compared it with reference implementations, and they wrote the evaluation code and ran the evaluations and analyses. We launched most of the training runs ourselves. We discussed the design and interpretation of the experiments with these tools, and some of the controlled experiments were suggested by them, but we decided the research question, the experiments, and the conclusions. For the paper, we wrote and revised the text and translated it into English in exchanges with these tools, based on our own notes and decisions. We had the two tools review each other's answers and also obtained mock reviews from them. These tools produced the tables and wrote the scripts that draw the figures we chose, and they were also used to find additional related work and to check citations against the original papers. We checked the numbers against the evaluation results and verified the cited papers in the original, and we take full responsibility for the content.

\section*{Acknowledgments}

This research was supported by the AI Computing Infrastructure Enhancement (GPU Rental Support) User Support Program funded by the Ministry of Science and ICT (MSIT), Republic of Korea (RQT-25-090165).

{
    \small
    \bibliographystyle{ieeenat_fullname}
    \bibliography{main,supp}
}

\input{supp}

\end{document}

%% file: preamble.tex
\makeatletter
\@ifundefined{@defaultunitsset}{%
  \def\@defaultunitsset#1#2#3{\@defaultunits#1\dimexpr#2#3\relax\relax\@nnil}%
  \long\gdef\put(#1,#2)#3{%
    \@killglue
    \@defaultunitsset\@tempdimc{#2}\unitlength
    \raise\@tempdimc
    \hb@xt@\z@{%
      \@defaultunitsset\@tempdimc{#1}\unitlength
      \kern\@tempdimc
      #3\hss}%
    \ignorespaces}%
}{}
\makeatother

%% file: supp_common.tex
\usepackage{stfloats}

\usepackage{array}
\usepackage{multirow}
\newcolumntype{L}[1]{>{\raggedright\arraybackslash}p{#1}}

\input{mainrefs}

\newif\ifSupFinal
\SupFinalfalse

\makeatletter
\newcommand{\SupClearPage}{\clearpage\global\@colroom\@colht\global\vsize\@colroom}
\makeatother

\graphicspath{{figures/}}

\newcommand{\MainFig}[1]{main-paper Fig.~\mainref{#1}}
\newcommand{\MainTab}[1]{main-paper Tab.~\mainref{#1}}
\newcommand{\MainSec}[1]{main-paper Sec.~\mainref{#1}}
\newcommand{\MainFigCap}[1]{Main-paper Figure~\mainref{#1}}
\newcommand{\MainTabCap}[1]{Main-paper Table~\mainref{#1}}

%% file: tables/tab_why.tex
\begin{table}[t]
\caption{Whether training diverges as D and what constrains the output are varied. Unless noted otherwise, the task is $64\times64$ SR, trained without R1 and R2 and with one seed. Rows marked ``after conv4'' have normalization at that one place only. Here $x$ is the feature after conv4, $x \to \cdot$ replaces it with what follows the arrow, and $[\cdot, \cdot]$ is concatenation along the channel dimension. The two D's with concatenation have the same number of channels. ``no norm., sigmoid + BCELoss'' is a D without normalization whose loss is computed with BCELoss after a sigmoid. With ``$\div$5{,}000'', the values G produces are divided by 5{,}000 throughout training, and with ``$\div$5{,}000, tanh'', tanh is further applied. With ``L1'' and ``perceptual loss'', the values G produces are output as they are and that loss is added to the adversarial loss. ``Diverged'' marks runs in which G's output values kept growing beyond the range of real images during training and D's loss stayed near 0. FID~\cite{fid} was measured between 50k outputs at 300k steps and 50k training images. With $[\mathrm{BN}(x), \mathrm{BN}(x)]$, two more runs with different seeds, trained up to 20k steps, diverged in the same way.}
\label{tab:why}
\centering
\small
\setlength{\tabcolsep}{4pt}
\begin{tabular}{@{}llc@{}}
\toprule
D & \begin{tabular}[b]{@{}l@{}}Output\\constraint\end{tabular} & FID $\downarrow$ \\
\midrule
BN in the body & none & diverged \\
BN in the body, with R1 and R2 & none & diverged \\
InstanceNorm after conv4 & none & diverged \\
LayerNorm after conv4 & none & diverged \\
$x \to \mathrm{BN}(x)$ after conv4 & none & diverged \\
$x \to [\mathrm{BN}(x), \mathrm{BN}(x)]$ after conv4 & none & diverged \\
$x \to [x, \mathrm{BN}(x)]$ after conv4 & none & 7.81 \\
\midrule
BN in the body & $\div$5{,}000 & 9.25 \\
BN in the body & $\div$5{,}000, tanh & 9.65 \\
BN in the body & L1 & 10.79 \\
BN in the body & perceptual loss & 8.20 \\
InstanceNorm after conv4 & $\div$5{,}000, tanh & 10.12 \\
LayerNorm after conv4 & $\div$5{,}000, tanh & 9.02 \\
\midrule
no norm., sigmoid + BCELoss$^{\dagger}$ & none & diverged \\
no norm., sigmoid + BCELoss$^{\dagger}$ & $\div$5{,}000, tanh & 13.27 \\
\bottomrule
\end{tabular}

\vspace{2pt}
{\footnotesize $^{\dagger}$Unconditional generation (no LR input); the other rows are SR.}
\end{table}

%% file: tables/tab_tasks64.tex
\begin{table*}[t]
\caption{The two approaches under which training did not diverge (\cref{tab:why}), compared on the four $64\times64$ tasks at 300k steps. The upper group lets D see the magnitude of G's output, and the lower group constrains the output on the G side. The first row is the reference that does neither. All rows were trained with the adversarial loss alone, without R1 and R2, and in the three conditional tasks D was given the condition for only 30\% of the images in each batch (\cref{sec:cond}). FID, LR-PSNR, and label consistency are means over three seeds. LR-PSNR is the PSNR between the output downscaled by 4 and the input LR, and label consistency is the mean intersection over union measured with a face-parsing network, divided by that of the ground-truth images. The minibatch std was run only on SR. Cells marked -- were not run or cannot be measured.}
\label{tab:four}
\centering
\small
\setlength{\tabcolsep}{3.5pt}
\begin{tabular}{@{}llcccccc@{}}
\toprule
 & & unconditional & \multicolumn{2}{c}{SR} & \multicolumn{2}{c}{semantic image synthesis} & inpainting \\
\cmidrule(lr){3-3}\cmidrule(lr){4-5}\cmidrule(lr){6-7}\cmidrule(lr){8-8}
D & Output constraint & FID $\downarrow$ & FID $\downarrow$ & LR-PSNR $\uparrow$ & FID $\downarrow$ & Label consistency $\uparrow$ & FID $\downarrow$ \\
\midrule
BN in the body & none & diverged & diverged & -- & diverged & -- & diverged \\
no normalization & none & 15.12 & 35.41 & 45.29 & 9.75 & 97.1\% & 6.99 \\
no normalization, minibatch std & none & -- & 32.63 & 46.75 & -- & -- & -- \\ \addlinespace[3pt]
\begin{tabular}[c]{@{}l@{}}no normalization, separate score\\from batch statistics (ours)\end{tabular} & none & 10.86 & 9.53 & 54.09 & 10.64 & 94.8\% & 7.00 \\
\midrule
no normalization & $\div$5{,}000 & 13.73 & 9.82 & 52.85 & 9.84 & 95.5\% & 8.16 \\
BN in the body & $\div$5{,}000, tanh & 8.35 & 9.67 & 50.43 & 12.09 & 95.4\% & 7.26 \\
\bottomrule
\end{tabular}

\end{table*}

%% file: tables/tab_sr256.tex
\begin{table*}[t]
\caption{$4\times$ SR of natural images trained on $256\times256$ crops. Measured on the 100 DIV2K validation images fed whole, with one seed per row. LR-PSNR is the PSNR between the output downscaled by 4 and the input LR, and PSNR is measured against the ground-truth HR image. FID was measured on $256\times256$ crops of the outputs and the ground truth. All rows use the same RRDB-based G, except the last, which uses a U-Net. The ``L1 + GAN'' row is the ESRGAN-style recipe with only the perceptual loss removed. The diverged row is the ESRGAN-style recipe with L1, the perceptual loss, and L1 pretraining removed, the GAN weight raised to 1, and D given the LR for all images. Our two rows differ from the rows above not only in the loss of G but also in D and the training settings (\cref{sec:sr256}).}
\label{tab:sr256}
\centering
\small
\setlength{\tabcolsep}{3pt}
\begin{tabular}{@{}lcccccccccc@{}}
\toprule
 & \multicolumn{3}{c}{Loss of G} & D is given & & & & & \\
\cmidrule(lr){2-4}
 & L1 & perceptual & adversarial & the LR for & LR-PSNR $\uparrow$ & PSNR $\uparrow$ & LPIPS $\downarrow$ & DISTS $\downarrow$ & FID $\downarrow$ \\
\midrule
Bicubically upscaled LR & & & & & 39.72 & 28.23 & 0.4120 & 0.1923 & 39.40 \\
L1 only & \checkmark & & & & 53.64 & 30.55 & 0.2674 & 0.1394 & 30.35 \\
L1 + GAN & \checkmark & & \checkmark & no images & 41.26 & 27.39 & 0.1789 & 0.1120 & 24.15 \\
\addlinespace[3pt]
\begin{tabular}[c]{@{}l@{}}L1 + perceptual + GAN\\(ESRGAN-style recipe)\end{tabular} & \checkmark & \checkmark & \checkmark & no images & 42.75 & 27.99 & 0.1155 & 0.0605 & 9.97 \\
\addlinespace[3pt]
\begin{tabular}[c]{@{}l@{}}The above without L1, perceptual\\loss, and L1 pretraining\end{tabular} & & & \checkmark & all images & \multicolumn{5}{c}{diverged; std of G's output 4.3M at 10k steps} \\
\midrule
GAN only (ours) & & & \checkmark & 30\% & 55.35 & 27.95 & 0.1459 & 0.0803 & 14.09 \\
GAN only (ours), U-Net G & & & \checkmark & 30\% & 51.03 & 27.65 & 0.1600 & 0.0905 & 16.23 \\
\bottomrule
\end{tabular}
\end{table*}

%% file: supp.tex
\clearpage
\setcounter{section}{0}\setcounter{figure}{0}\setcounter{table}{0}\setcounter{equation}{0}
\renewcommand{\thesection}{\Alph{section}}
\renewcommand{\thefigure}{S\arabic{figure}}
\renewcommand{\thetable}{S\arabic{table}}
\renewcommand{\theequation}{S\arabic{equation}}
\renewcommand{\theHsection}{supp.\Alph{section}}
\renewcommand{\theHfigure}{supp.\arabic{figure}}
\renewcommand{\theHtable}{supp.\arabic{table}}
\renewcommand{\theHequation}{supp.\arabic{equation}}
\setcounter{dbltopnumber}{2}\renewcommand{\dbltopfraction}{0.9}\renewcommand{\dblfloatpagefraction}{0.7}
\setcounter{topnumber}{2}\renewcommand{\topfraction}{0.85}\renewcommand{\textfraction}{0.1}\renewcommand{\floatpagefraction}{0.8}

\maketitlesupplementary

\input{en/0_opening}
\input{en/A_impl}
\input{en/B_magnitude}
\input{en/C_fourtasks}
\input{en/D_condition}
\input{en/E_sr256}

%% file: en/0_opening.tex
This supplementary material follows the order of the main paper and gives implementation details as well as results that could not be included there. Figures, tables, and sections of the main paper are cited as ``main-paper Fig.~2'', and the figures and tables of this supplementary material carry the prefix S. Where we show a value from the main paper again, we say so, and for runs and measurements that are not in the main paper we state what they are where they appear. As in the main paper, G and D denote the generator and the discriminator, SR super-resolution, LR the low-resolution image, and BN batch normalization. We will release the code used for training and evaluation.
\begin{itemize}
  \setlength{\itemsep}{1pt}
  \item \textbf{\cref{sec:impl}. Implementation and evaluation details} (main-paper Sec.~\mainref{sec:why}--\mainref{sec:sr256})
  \item \textbf{\cref{sec:mag}. Magnitude of G's output} (main-paper Sec.~\mainref{sec:why})
  \item \textbf{\cref{sec:four}. The four $64\times64$ tasks} (main-paper Sec.~\mainref{sec:tasks})
  \item \textbf{\cref{sec:supp-cond}. Does G follow the input LR?} (main-paper Sec.~\mainref{sec:cond})
  \item \textbf{\cref{sec:sr}. Natural-image SR at $256\times256$} (main-paper Sec.~\mainref{sec:sr256})
\end{itemize}

%% file: en/A_impl.tex
\section{Implementation and evaluation details}
\label{sec:impl}

\begin{figure*}[t]
  \centering
  \includegraphics[width=\linewidth]{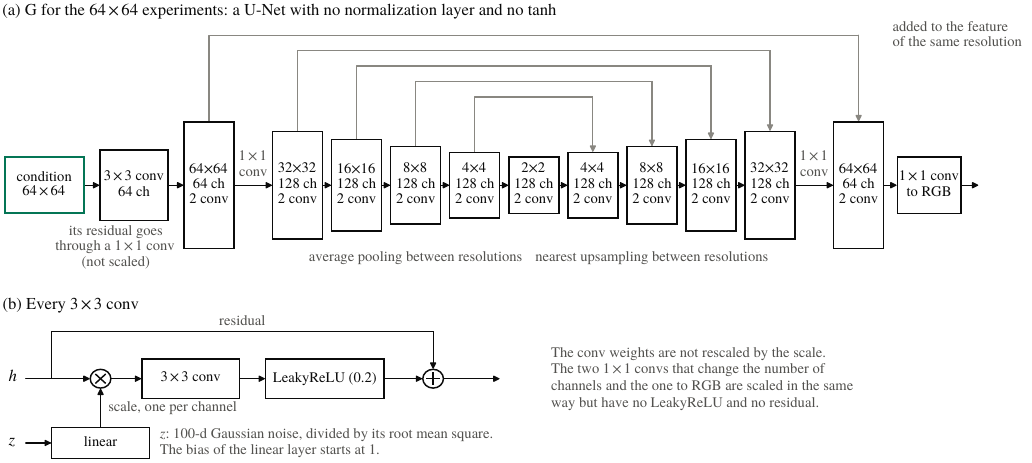}
  \caption{G for the $64\times64$ experiments. (a) The whole network. (b) Inside one $3\times3$ conv.}
  \label{fig:g}
\end{figure*}

\begin{figure*}[t]
  \centering
  \includegraphics[width=\linewidth]{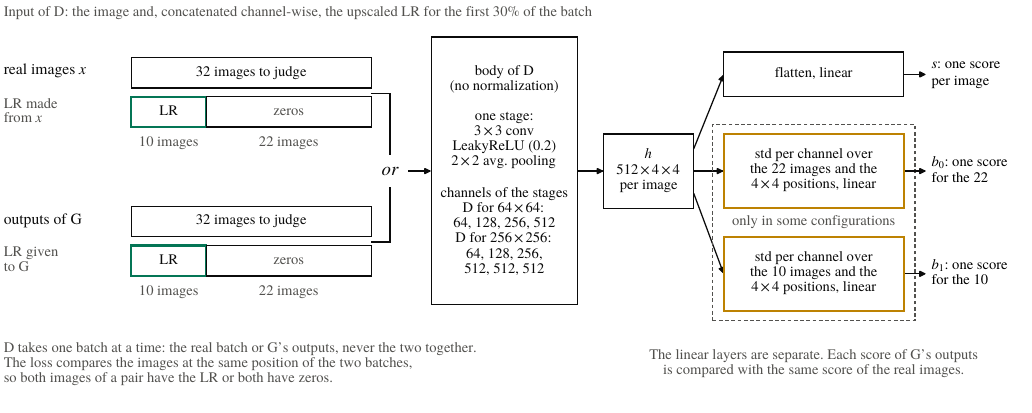}
  \caption{D and its input, drawn for SR. The two scores inside the dashed box exist only in the configurations in which D outputs a separate score computed from batch statistics (\MainTab{tab:four}); in the other configurations D outputs only the per-image score. The configuration with BN in the body and the D of the ESRGAN-style recipe are described in \cref{sec:impl-d}, and what takes the place of the LR in the other tasks is shown in \cref{fig:io}.}
  \label{fig:d}
\end{figure*}

\subsection{Structure of G}
\label{sec:impl-g}

\begin{table}[!htb]
\caption{Number of parameters of the models, and the standard deviation (std) of the output of G at initialization (mean over three initialization seeds). The values in (a) were measured on the SR model among the four tasks. The std of the real images paired with the inputs used here is 0.54 at $64\times64$ and 0.60 at $256\times256$. ``Our setup'' and ``ESRGAN-style recipe'' are the names used in the main paper (\MainSec{sec:tasks} and Sec.~\mainref{sec:sr256}).}
\label{tab:models}
\centering
\footnotesize
\setlength{\tabcolsep}{3pt}
\input{tables/en/tab_models}

\vspace{3pt}
\parbox{\linewidth}{\footnotesize\raggedright
$^{\ast}$Initialization. In the U-Net G, the conv weights are initialized slightly smaller than in He initialization (a std 0.56 times as large), and the linear layers that produce the per-channel scales have their bias set to 1. The RRDB G uses the initialization of the public ESRGAN implementation.\\[2pt]
$^{\dagger}$A reduced version of the D of ESRGAN (\cref{sec:impl-d}).\\[2pt]
$^{\ddagger}$The VGG19 used by the perceptual loss of ESRGAN~\cite{esrgan}. The row of \MainTab{tab:why} that adds the perceptual loss uses the same network.}
\end{table}

The four $64\times64$ tasks (unconditional generation, SR, semantic image synthesis, and inpainting) use the same U-Net except on the input and output sides (\cref{fig:g}; the input and output of each task are described in \MainSec{sec:tasks}). We did not adopt the G of StyleGAN2~\cite{stylegan2} or R3GAN~\cite{r3gan} as a whole, but took only two elements from them, in simplified form (\cref{fig:g}(b)). From StyleGAN2 we took the modulation, which scales each convolution (conv) per channel by values computed from the noise $z$, and from R3GAN the residual connection around each $3\times3$ conv. From the residual block of R3GAN we removed the two $1\times1$ convs and kept a single $3\times3$ conv. We did not adopt the mechanism of StyleGAN2 that divides the conv weights after the scaling to keep the magnitude, nor R3GAN's zero initialization of the last conv of each block, which keeps the values from blowing up.

For $256\times256$ SR we used two G's. In \MainTab{tab:sr256}, only the G of the last row is a U-Net; in all the other rows, G is the G of ESRGAN~\cite{esrgan} with the number of residual-in-residual dense blocks (RRDBs) reduced from 23 to 6 (\cref{tab:models}). This G has the same architecture as the small model released in the official Real-ESRGAN repository (RealESRGAN\_x4plus\_anime\_6B)~\cite{realesrgan}. The G of the last row uses the U-Net of \cref{fig:g}, with its $64\times64$ stage also widened to 128 channels, as its body on the $64\times64$ LR. It then appends two stages, each of which upsamples by 2 with nearest-neighbor interpolation and applies two $3\times3$ convs (128 channels at $128\times128$ and 64 channels at $256\times256$). Finally, the bilinearly upscaled LR is added.

\begin{table*}[t]
\caption{Training settings. All runs use a batch of 32 images and the Adam optimizer. Adam's $(\beta_1, \beta_2)$ is $(0, 0.99)$ for the $64\times64$ runs and our setup, and $(0.9, 0.99)$ for the other four. One update of G counts as one step, and in the runs that have a D, D is also updated once per step. The steps of ``L1 + GAN'' and the ESRGAN-style recipe are counted after starting from the G trained with L1 alone. ``Relativistic average'' is the adversarial loss used by ESRGAN~\cite{esrgan}.}
\label{tab:train}
\centering
\footnotesize
\setlength{\tabcolsep}{4pt}
\input{tables/en/tab_train}
\end{table*}

\subsection{Structure of D}
\label{sec:impl-d}

\begin{figure}[!htb]
  \centering
  \includegraphics[width=\linewidth]{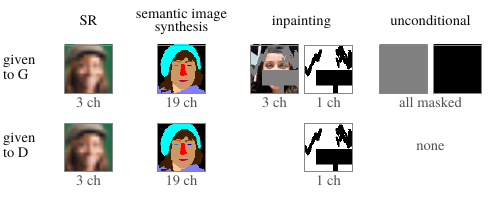}
  \caption{What is given to G and what is concatenated to the input of D in the four $64\times64$ tasks. The examples are the inputs used in the first row of \MainFig{fig:four}.}
  \label{fig:io}
\end{figure}

D receives the image to be judged with the condition concatenated channel-wise (\cref{fig:d}). A real image is paired with its own condition, and an output of G with the condition given to G. What is concatenated in each task is shown in \cref{fig:io}; in $256\times256$ SR, too, the LR is bilinearly upscaled to the size of the image to be judged and concatenated.

D is given the condition only for the images at fixed positions in the batch; for the other images, the condition channels are filled with 0. The fraction of images for which D is given the condition is 30\% by default (\cref{fig:d}), and the fraction used in each run is listed in the last column of \cref{tab:train}. The real images and the outputs of G are fed to D as separate batches. G always receives the condition.

D outputs one score $s$ per image (\cref{fig:d}). We did not use the PatchGAN approach~\cite{pix2pix}, which divides the image into patches and outputs a score for each patch. The other D's in \MainTab{tab:why} and Tab.~\mainref{tab:four} modify the body of \cref{fig:d}, which has no normalization, as follows. In ``BN in the body'', BN is placed after every conv except the first, before the LeakyReLU. The minibatch std~\cite{progan} follows the computation in the official implementation of StyleGAN2~\cite{stylegan2}; it is computed separately over the images that are given the condition and over those that are not, and appended as one channel to the $8\times8$ feature before the fourth conv. In ``no normalization, separate score from batch statistics'', D additionally outputs the scores inside the dashed box of \cref{fig:d}. The images that are given the condition and those that are not are grouped separately because their inputs to D differ, and in unconditional generation the whole batch forms one group. The scores inside the dashed box are also outputs of D, so when G is trained, their gradient flows through the standard deviation to every image in the group. We also used this configuration for $256\times256$ SR; the main paper calls it our setup (\MainSec{sec:tasks}).

In $256\times256$ SR, the D of the ESRGAN-style recipe that we compare with (\MainSec{sec:sr256}) is the D of ESRGAN~\cite{esrgan} reduced so that it has the same number of convs and the same channel widths as our D. The original stacks a $3\times3$ conv and a stride-2 $4\times4$ conv at each resolution and has 21.06M parameters for a $256\times256$ input; we replaced these with one $3\times3$ conv and average pooling at each resolution (the number of parameters after the reduction is in \cref{tab:models}) and kept the BN in the body and the two linear layers at the end.

\subsection{Data}
\label{sec:impl-data}

For the $64\times64$ experiments, we trained on FFHQ~\cite{ffhq} downscaled to $64\times64$, and the LR for SR is the $64\times64$ image bicubically downscaled by 4 with antialiasing. The labels for semantic image synthesis were produced with the face-parsing network released by FFHQ-Aging~\cite{ffhqaging} (a DeepLabV3 trained on CelebAMask-HQ~\cite{celebamaskhq}, with 19 classes). For the inpainting masks we used the random masks of CoModGAN~\cite{comodgan} (brush strokes and rectangles). With these masks, the masked fraction of the image is mostly between 60\% and 80\%, and larger masks are rare. We therefore replaced some of the masks covering more than 60\% with masks covering a larger area, so that the masked fraction is spread evenly between 60\% and 100\%.

For the $256\times256$ runs we used, as ESRGAN does, the 800 training images of DIV2K~\cite{div2k}, the 2{,}650 images of Flickr2K~\cite{flickr2k}, and OST~\cite{ost}, tiled into $256\times256$ crops without gaps. Excluding the images too small to yield a $256\times256$ crop, OST has 8{,}984 images. The LR was made by bicubically downscaling each crop by 4 with antialiasing, clipping it to the valid range, and rounding it to 8 bits. Neither the $64\times64$ nor the $256\times256$ runs used augmentation such as flips or rotations.

\subsection{Training settings}
\label{sec:impl-train}

\Cref{tab:train} collects the training settings. In the runs whose loss is listed there as relativistic paired, the loss of D is the sum of the relativistic paired losses~\cite{rgan,r3gan} applied to the scores that D outputs. The per-image score $s$ is compared between each real image and the output of G paired with it, and the batch-statistics score $b_u$ between the group of real images and the group of outputs of G. Writing the batch of real images as $X = \{x_1, \dots, x_B\}$, the batch of outputs of G as $\hat{X} = \{\hat{x}_1, \dots, \hat{x}_B\}$, and $\mathrm{sp}(t) = \log(1 + e^{t})$, we have
\begin{align*}
  \mathcal{L}_D &= \frac{1}{B}\sum_{n=1}^{B}\mathrm{sp}\bigl(s(\hat{x}_n) - s(x_n)\bigr) \\
  &\quad + \lambda\sum_{u}\mathrm{sp}\bigl(b_u(\hat{X}) - b_u(X)\bigr).
\end{align*}
The second term is summed over the groups ($b_0$ and $b_1$ in \cref{fig:d}) and exists only when D outputs a separate score from batch statistics (``no normalization, separate score from batch statistics'' at $64\times64$ and our setup at $256\times256$). The other configurations use only the first term. We set $\lambda$ to 0.5. The loss of G is the same expression with the real images and the outputs of G swapped in each term.

In our setup at $256\times256$ we also applied R1 and R2~\cite{r3gan} to the sum of all the scores that D outputs (the strength and the interval are in \cref{tab:train}). R3GAN starts training with a large strength and decreases it, and changes the learning rate, the $\beta_2$ of Adam, and the half-life of the exponential moving average of G's weights along with it; we did not use such schedules. We kept the learning rate fixed without searching for a better schedule, and set the half-life of the moving average to 20k images (a decay of 0.9989 per step). The $64\times64$ experiments used the same moving average.

At $256\times256$, the three runs ``L1 only'', ``L1 + GAN'', and the ESRGAN-style recipe followed the training settings of BasicSR~\cite{basicsr}, the public implementation of ESRGAN~\cite{esrgan}. We used the losses and their weights, the perceptual loss, Adam's $\beta$ values, and the moving average of those settings unchanged. The moving-average decay of 0.999 corresponds to a half-life of about 22k images, practically the same as the half-life of 20k images in our setup. What we changed is the following: G was reduced to 6 RRDBs and D was replaced with the reduced D (\cref{sec:impl-g,sec:impl-d}); the crops were enlarged to $256\times256$ with a batch of 32, and the number of steps and the points at which the learning rate is reduced were reset accordingly (the amount of training is in \cref{tab:train}); and flips and rotations were not used, as in our runs. How the amount of training of these three runs was set is described in \cref{sec:sr-esrgan}.

\subsection{Evaluation}
\label{sec:impl-eval}

LR-PSNR is the peak signal-to-noise ratio (PSNR) between the output, downscaled by 4 with the same bicubic interpolation (with antialiasing) used to make the LR, and the LR given to G, measured over the three RGB channels. The other metrics follow common practice in SR. PSNR is measured on the luminance channel after removing 4 pixels from each border, and LPIPS~\cite{lpips} uses AlexNet features. The FID~\cite{fid} at $256\times256$ was measured on 4{,}808 crops each from the outputs and from the ground truth, both tiled into $256\times256$ crops without gaps at the same positions. For $64\times64$ inpainting, the FID was measured on 47{,}740 images, excluding the fully masked inputs (the same holds for \MainTab{tab:four}). This is because a fully masked input leaves no part of the image and is thus the same input as in unconditional generation. Label consistency was measured by extracting the labels again from the outputs with the network that produced the labels (\cref{sec:impl-data}).

During training the output of G is not clipped; it is clipped to $[-1, 1]$ and rounded to 8 bits only when images are saved or evaluated. Measured on the outputs before clipping and rounding, the LR-PSNR of the five runs of \MainTab{tab:sr256} did not change by more than 0.6 dB, and that of our setup remained higher than that of the L1-only G.

%% file: tables/en/tab_models.tex
\begin{tabular*}{\linewidth}{@{\extracolsep{\fill}}>{\raggedright\arraybackslash\hangindent=0.8em\hangafter=1}m{2.3cm}ccccc@{}}
\multicolumn{6}{@{}l}{(a) The four $64\times64$ tasks} \\[1pt]
\toprule
 & \multicolumn{2}{c}{G} & \multicolumn{2}{c}{D} & \\
\cmidrule(lr){2-3}\cmidrule(lr){4-5}
 & \multicolumn{2}{c}{U-Net} & \multicolumn{2}{c}{all configurations} & \\
\midrule
Parameters & \multicolumn{2}{c}{3.11M} & \multicolumn{2}{c}{1.56M--1.57M} & \\
Std of the output at initialization\rlap{$^{\ast}$} & \multicolumn{2}{c}{1{,}360} & \multicolumn{2}{c}{--} & \\
\bottomrule
\addlinespace[8pt]
\multicolumn{6}{@{}l}{(b) $256\times256$ SR} \\[1pt]
\toprule
 & \multicolumn{2}{c}{G} & \multicolumn{2}{c}{D} & \\
\cmidrule(lr){2-3}\cmidrule(lr){4-5}
 & \multirow{2}{*}{6 RRDBs} & \multirow{2}{*}{U-Net} & ESRGAN- & our & \multirow{2}{*}{VGG19$^{\ddagger}$} \\
 & & & style\rlap{$^{\dagger}$} & setup & \\
\midrule
Parameters & 4.47M & 3.97M & 7.09M & 6.28M & 20.02M \\
Std of the output at initialization\rlap{$^{\ast}$} & 0.039 & 7{,}961 & -- & -- & -- \\
\midrule
\multicolumn{6}{@{}l}{Models used by each row of \MainTab{tab:sr256}} \\
\hangindent=1.8em\hspace*{1em}L1 only & \checkmark &  &  &  &  \\
\hangindent=1.8em\hspace*{1em}L1 + GAN & \checkmark &  & \checkmark &  &  \\
\hangindent=1.8em\hspace*{1em}ESRGAN-style recipe & \checkmark &  & \checkmark &  & \checkmark \\
\hangindent=1.8em\hspace*{1em}Diverged row & \checkmark &  & \checkmark &  &  \\
\hangindent=1.8em\hspace*{1em}Our setup & \checkmark &  &  & \checkmark &  \\
\hangindent=1.8em\hspace*{1em}Our setup, U-Net G &  & \checkmark &  & \checkmark &  \\
\bottomrule
\end{tabular*}

%% file: tables/en/tab_train.tex
\begin{tabular}{@{}L{2.7cm}L{3.2cm}L{3.9cm}L{2.2cm}L{2.1cm}L{1.6cm}@{}}
\toprule
Run & Loss of G & Learning rate & Amount of training & R1 and R2 & Images for which D is given the condition \\
\midrule
The four $64\times64$ tasks & Adversarial loss (relativistic paired). Two rows of \MainTab{tab:why} add L1 or the perceptual loss to it$^{\dagger}$ & Fixed at $10^{-4}$ for both G and D & 300k steps from scratch & None, except one row of \MainTab{tab:why} (SR, strength 5, every step) and the last row of \cref{tab:fourd} (four tasks, strength 50, every 16 steps) & 30\% by default; 0\% for unconditional; 0\%, 30\%, and 100\% in \MainFig{fig:cond} \\
\midrule
\multicolumn{6}{@{}l}{$256\times256$ SR (the runs of \MainTab{tab:sr256})} \\
\addlinespace[2pt]
L1 only & L1 & Schedule of the public ESRGAN implementation, adapted to the amount of training & About 120k steps from scratch & -- & -- \\
\addlinespace[2pt]
L1 + GAN & $0.01\,$L1 $+$ $0.005\,$adversarial loss (relativistic average) & Schedule of the public ESRGAN implementation, adapted to the amount of training & 200k steps, starting from the L1-only G & None & No images \\
\addlinespace[2pt]
ESRGAN-style recipe & The above plus the perceptual loss with weight 1 & Same as above & Same as above & None & No images \\
\addlinespace[2pt]
The above without L1, perceptual loss, and L1 pretraining (the diverged row of \MainTab{tab:sr256}) & Adversarial loss (relativistic average) & Same as above & From scratch; diverged & None & All images \\
\midrule
Our setup & Adversarial loss (relativistic paired) & Fixed at $10^{-4}$ for both G and D & 1M steps from scratch & Strength 5; computed once every 16 steps, multiplied by 16, and added & 30\% \\
\addlinespace[2pt]
Our setup, U-Net G & Same as above & Same as above & 1M steps from scratch & Same as above & 30\% \\
\bottomrule
\end{tabular}

\vspace{3pt}
\parbox{\linewidth}{\footnotesize\raggedright
$^{\dagger}$The weights follow the ratios of the ESRGAN-style recipe (the ESRGAN-style recipe row below). Since our adversarial loss has a weight of 1, L1 is added with a weight of 2 and the perceptual loss with a weight of 200 to keep the same ratios.}

%% file: en/B_magnitude.tex
\SupClearPage
\section{Magnitude of G's output: additional analysis}
\label{sec:mag}

\begin{figure*}[t]
  \centering
  \includegraphics[width=\linewidth]{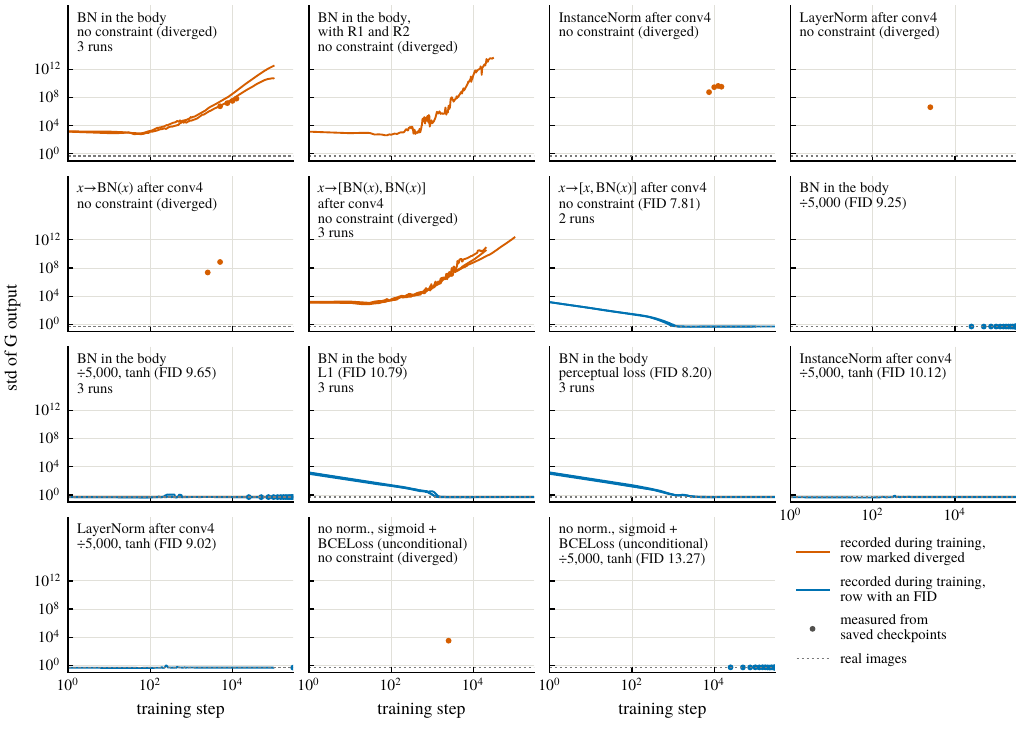}
  \caption{Std of the output values that G produces during training and that are fed to D as they are, for each row of \MainTab{tab:why} (measured in the same way as \MainFig{fig:runaway}(a)). Each panel is one row of the table, and the panels without a note are SR. For each configuration we plot every run that we trained, using the records up to the submission of the main paper, and the number of runs is given only in the panels with two or more. Each line is one run, and the dots are values measured in the same way from the remaining checkpoints, at steps where the value was not recorded during training. The FID in parentheses is the value in \MainTab{tab:why}. In each panel with an FID, one run had reached 300k steps when the main paper was submitted, except the panel with BN in the body and ``$\div$5{,}000, tanh'', where three had (the three values are in \cref{tab:fourseeds}, and the value in parentheses is that of run 1).}
  \label{fig:tab1curves}
\end{figure*}

\begin{figure*}[t]
  \centering
  \includegraphics[width=\linewidth]{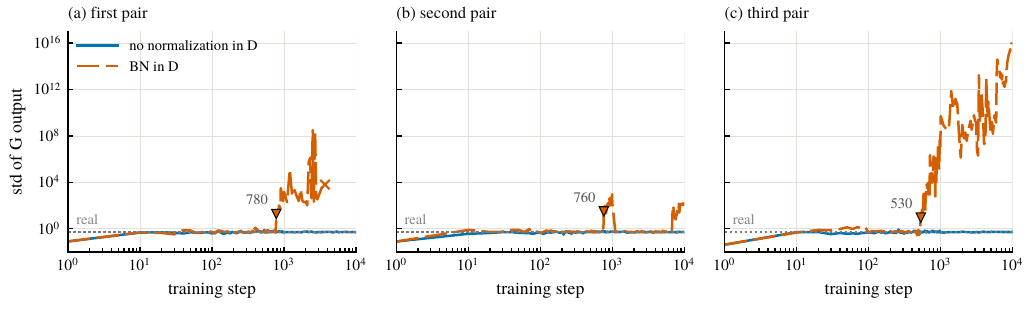}
  \caption{The six runs of \MainFig{fig:runaway}(b), drawn two per panel: the two runs in a panel start from the same seed and differ only in whether D has BN. The triangle and the number next to it mark the step at which the std of the output of the run with BN first exceeded ten times that of real images. D is the D of \cref{fig:d} without the batch-statistics score. The loss is relativistic paired, without R1 and R2, and D is given the LR for 30\% of the images in each batch. Only the run with BN in panel (a) stopped at 3{,}700 steps (cross). These runs are different from the diverged row of \MainTab{tab:sr256}.}
  \label{fig:six}
\end{figure*}

\subsection{Output values of the diverged runs}
\label{sec:mag-out}
\MainTabCap{tab:why} reports for each row only whether training diverged and the FID, so we checked in \cref{fig:tab1curves} whether this difference between rows also appears in the magnitude of the output. In every diverged row, the output values far exceeded those of real images; conversely, in the rows with an FID, they were at the magnitude of real images wherever we measured, or came down to it early in training and stayed there. In \MainFig{fig:runaway}(b) the six lines overlap and the course of each run is hard to follow, so \cref{fig:six} draws the runs with the same seed two per panel. One of the runs with BN returned to the magnitude of real images but eventually blew up again (\cref{fig:six}(b)).

\begin{table}[!htb]
\caption{Std of the output of G during training in $256\times256$ SR, with and without BN in D while the relativistic average loss is kept. In all three runs, D is the D of the ESRGAN-style recipe, it is given the LR for all images, and R1 and R2 are not used. In the first row, the learning rate and Adam's $\beta$ values follow the public ESRGAN implementation, and in the two rows below they are those of our setup (\cref{tab:train}). The values were measured from saved checkpoints. The record of the second row ends at 5{,}000 steps, and the third row was run after the main paper was submitted. Each row has one seed, and the seeds differ.}
\label{tab:collapse256}
\centering
\footnotesize
\setlength{\tabcolsep}{3pt}
\input{tables/en/tabB_collapse256}
\end{table}

The diverged row of \MainTab{tab:sr256} has BN in the body of D, and its loss is the relativistic average loss used by ESRGAN (\cref{tab:train}). The three pairs of \cref{fig:six} use the relativistic paired loss, so it was not known whether removing BN also keeps the output from blowing up under the relativistic average loss. We therefore compared a run with BN in D and a run without it while keeping the relativistic average loss (the lower two rows of \cref{tab:collapse256}). With BN, the output values blew up as in the row of \MainTab{tab:sr256}; without BN, they stayed at the magnitude of real images. This comparison looks only at the magnitude of the output, so we do not extend it to the claim that training succeeds under the relativistic average loss once BN alone is removed.

\begin{figure*}[t]
  \centering
  \includegraphics[width=\linewidth]{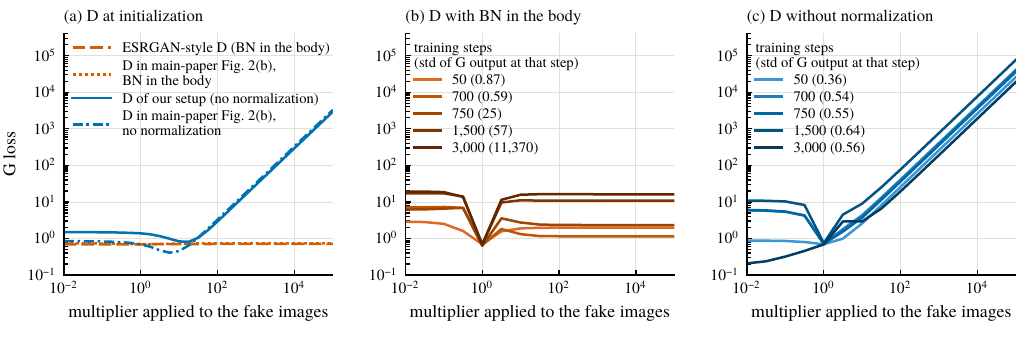}
  \caption{G loss when the fake images fed to D in $256\times256$ SR are multiplied by a constant (the same measurement as \MainFig{fig:runaway}(c)). The fake images are the same for all lines: the outputs of the G of our setup in \MainTab{tab:sr256} on 256 crops, each $256\times256$, from the DIV2K validation images (std 0.56 at a multiplier of 1). In (a), the value for the D of our setup includes the term of the batch-statistics score. For the runs of \MainFig{fig:runaway}(b), the D from around the time the output blew up was not kept. After the main paper was submitted, we therefore reran one of those three pairs, the pair in \cref{fig:six}(c), with the same seed, and (b) and (c) use D's taken during training in this rerun. Even with the same seed, the step at which the output blew up differs from that of the original run.}
  \label{fig:response256}
\end{figure*}

\subsection{Response of D to the magnitude of the output}
\label{sec:mag-response}
\MainFigCap{fig:runaway}(c) measures only the D for $64\times64$, so we measured the D's actually used at $256\times256$ in the same way (\cref{fig:response256}(a)). In \MainFig{fig:runaway}(c) and \cref{fig:response256}, the G loss is exactly the relativistic loss used in training, so real images are fed to D along with the fake images. As in training, the two are fed separately so that BN uses the statistics of each batch, and the multiplier is applied only to the fake images (not to the real images or to the LR that D is given). The fake images of \MainFig{fig:runaway}(c) are the outputs of the G trained for 300k steps with the D without normalization in \MainFig{fig:runaway}(a), and the BCELoss line in that figure was also measured with the same SR D as the other lines. The run that diverged with BCELoss in \MainTab{tab:why} is unconditional, but this line is meant to change only how the loss is computed, on the same D. At initialization, the D's with BN, including the D of the ESRGAN-style recipe, kept the G loss almost unchanged even when the fake images were multiplied by 100{,}000, whereas with the D's without normalization the G loss grew almost in proportion to the multiplier at large multipliers, as at $64\times64$.

D at initialization alone does not show how D responds around the time the output blows up. We therefore took D at five points during training and measured it with the same fake images (\cref{fig:response256}(b), (c)). In the run with BN, the std of the output of G was 0.59 at 700 steps and 25 at 750 steps (legend of \cref{fig:response256}(b)), so the D's at these two points are those just before and just after the output blew up. For the D with BN, at all five points the G loss at a multiplier of 10 was larger than at a multiplier of 1, but beyond 10 it hardly grew any further. For the D without normalization, it kept growing at large multipliers as well. This is, however, an observation from a single pair of runs. Moreover, what this measurement shows is only that the D with BN was insensitive to large multipliers also around the time the output blew up; it does not show what makes the output of G keep growing.

\subsection{Configurations with only the division or only tanh}
\label{sec:mag-div}
\begin{table}[!htb]
\caption{FID at 300k steps at $64\times64$ with a D that has BN in its body, when the G side uses only the division by 5{,}000, only tanh, or both. Cells marked -- were not run. The ``$\div$5{,}000'' and ``tanh only'' columns have one seed per cell, except the unconditional cell with only the division, which has three (two of the three were run after the main paper was submitted).}
\label{tab:div}
\centering
\footnotesize
\setlength{\tabcolsep}{3pt}
\input{tables/en/tabB_div}

\vspace{3pt}
\parbox{\linewidth}{\footnotesize\raggedright
$^{\ast}$Value from \MainTab{tab:why}.\quad $^{\dagger}$Values from \MainTab{tab:four} (mean of three seeds).\\
$^{\ddagger}$The output did not blow up; it saturated at the ends of tanh.}
\end{table}

In \MainTab{tab:why}, training succeeded on SR with a D that has BN in its body when the values G produces were only divided. We examined whether this also holds on the other tasks and whether tanh alone is enough (\cref{tab:div}). With only the division, training succeeded on three tasks, and the output values were at the magnitude of real images wherever we measured, but on unconditional generation the output blew up and training diverged. With only tanh, training diverged on both tasks we tried. As \MainSec{sec:tasks} states, the configuration with which training succeeded on all four tasks is the one that uses both (\MainTab{tab:four}).

%% file: tables/en/tabB_collapse256.tex
\begin{tabular*}{\linewidth}{@{\extracolsep{\fill}}>{\raggedright\arraybackslash\hangindent=0.8em\hangafter=1}p{2.8cm}crrrr@{}}
\toprule
 & & \multicolumn{4}{c}{Training step} \\
\cmidrule(l){3-6}
Run & \begin{tabular}[b]{@{}c@{}}BN\\in D\end{tabular} & 2{,}500 & 5{,}000 & 7{,}500 & 10{,}000 \\
\midrule
Diverged row of \MainTab{tab:sr256} & yes & 705 & 25{,}477 & 863 & 4{,}297{,}520 \\
\midrule
\multicolumn{6}{@{}l}{Runs with and without BN in D} \\
\addlinespace[2pt]
Our setup of \MainTab{tab:sr256} with D and the loss replaced by those of the ESRGAN-style recipe & yes & 597 & 1{,}187 & -- & -- \\
\addlinespace[2pt]
The row above with BN removed from D and the bias of the preceding convs enabled & no & 0.56 & 0.55 & 0.58 & 0.54 \\
\midrule
\multicolumn{6}{@{}l}{The std of the real images paired with the inputs used here is 0.53.} \\
\bottomrule
\end{tabular*}

%% file: tables/en/tabB_div.tex
\begin{tabular*}{\linewidth}{@{\extracolsep{\fill}}lccc@{}}
\toprule
 & \multicolumn{3}{c}{Output constraint} \\
\cmidrule(l){2-4}
Task & $\div$5{,}000 & tanh only & $\div$5{,}000, tanh$^{\dagger}$ \\
\midrule
unconditional & diverged & diverged$^{\ddagger}$ & 8.35 \\
SR & 9.25$^{\ast}$ & diverged$^{\ddagger}$ & 9.67 \\
semantic image synthesis & 9.52 & -- & 12.09 \\
inpainting & 10.33 & -- & 7.26 \\
\bottomrule
\end{tabular*}

%% file: en/C_fourtasks.tex
\SupClearPage
\section{The four $64\times64$ tasks: additional results}
\label{sec:four}

\begin{table*}[t]
\caption{The values of \MainTab{tab:four} listed per seed. For each task, runs 1, 2, and 3 are three runs trained separately with different seeds, so values in the same row but under different tasks come from different runs. The ``mean (main paper)'' rows repeat the values of \MainTab{tab:four}, which are means computed from the values before rounding. The first row of \MainTab{tab:four} (BN in the body, no output constraint), which diverged and has no values, is not shown. -- marks the cells that were not run with three seeds and thus have no value in the main paper (the values measured with one seed are in \cref{tab:fourd}). As in \MainTab{tab:four}, all values were measured at 300k steps on the images used for training.}
\label{tab:fourseeds}
\centering
\footnotesize
\setlength{\tabcolsep}{3pt}
\input{tables/en/tabC_seeds}

\vspace{3pt}
\parbox{\linewidth}{\centering\footnotesize
$^{\ast}$The two values coincide by chance. Before rounding, the FID is 39.765 and the LR-PSNR is 39.767.}
\end{table*}

\begin{table*}[t]
\caption{\MainTabCap{tab:four} extended in two ways. It examines whether training also succeeds on the other tasks with the two D's that the main paper reports only for SR, and how the values change when R1 and R2 are applied to the D with the batch-statistics score. All runs were trained with the adversarial loss alone, with nothing constraining G's output. The ``same setting, another seed'' row is a run that had stopped at 100k steps and was continued to 300k steps after the main paper was submitted. As in \MainTab{tab:four}, all values were measured at 300k steps on the images used for training.}
\label{tab:fourd}
\centering
\footnotesize
\setlength{\tabcolsep}{4pt}
\input{tables/en/tabC_dconfig}

\vspace{3pt}
\parbox{\linewidth}{\centering\footnotesize
$^{\dagger}$Values from the main paper: 32.63 and 46.75 are from \MainTab{tab:four} (mean of three seeds), and 7.81 is from \MainTab{tab:why}.}
\end{table*}

\begin{figure*}[tp]
  \centering
  \includegraphics[width=\linewidth]{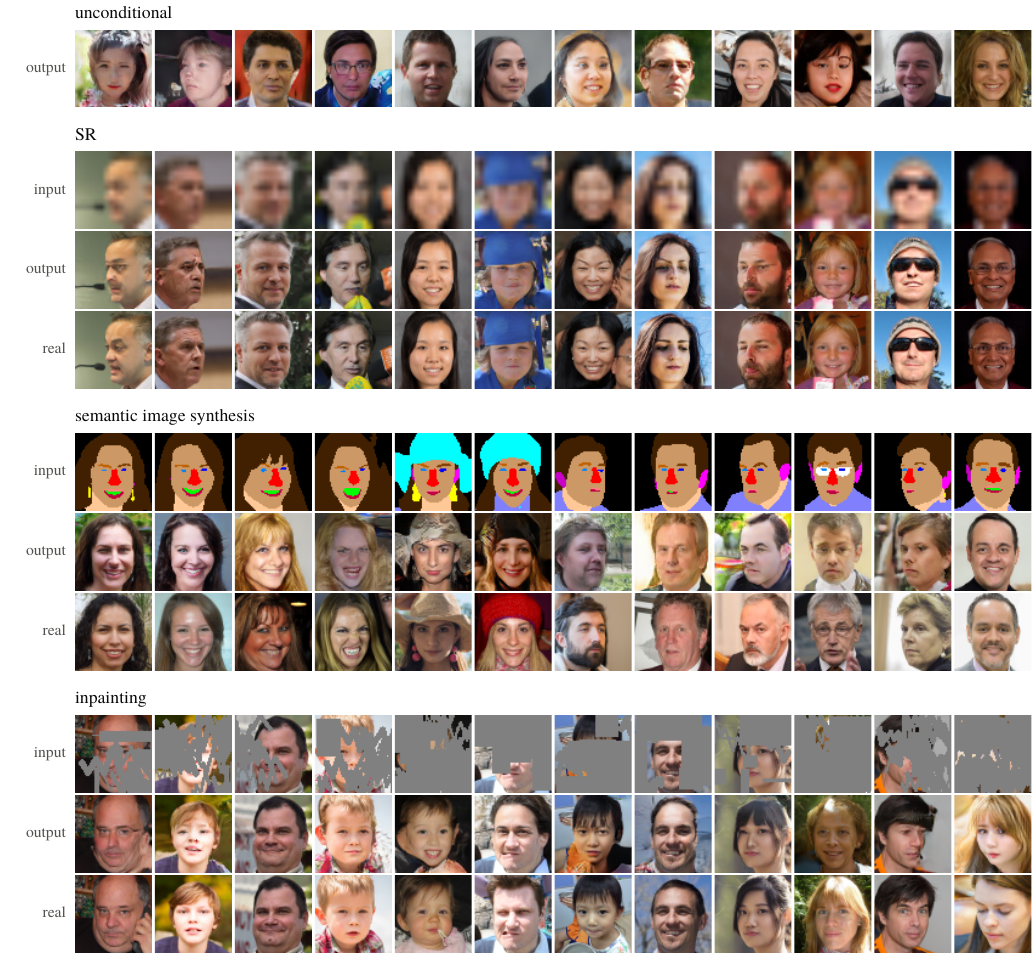}
  \caption{Outputs at 300k steps for randomly drawn inputs, from the same runs as the ``ours'' column of \MainFig{fig:four} (for each task, run 3 of the ``no normalization, separate score from batch statistics'' row of \cref{tab:fourseeds}).}
  \label{fig:fourgrid}
\end{figure*}

\subsection{Results with other seeds and configurations}
\label{sec:four-seeds}

\MainTabCap{tab:four} gives only the mean of three seeds, so we list the values of the three runs separately (\cref{tab:fourseeds}). The differences that \MainSec{sec:tasks} describes as large remain when viewed per seed. The exception is the configuration with BN in the body and G's output divided and then bounded with tanh, on semantic image synthesis. The values of this configuration varied widely with the seed. Runs 1 and 2 had a high FID and low label consistency, whereas run 3 was comparable to the other configurations. Runs 1 and 2 are the runs that produced a larger number of smeared images at 300k steps (\cref{sec:four-fail}). Thus, on this task, the statements ``this configuration has the highest FID'' and ``the D with the batch-statistics score has the lowest label consistency'' hold for the means but not for every seed.

The main paper reports the D with $[x, \mathrm{BN}(x)]$ and the D with the minibatch std only for SR (\MainTab{tab:why} and Tab.~\mainref{tab:four}). Neither D diverged up to 300k steps on the other tasks, nor did the SR run of $[x, \mathrm{BN}(x)]$ with another seed (\cref{tab:fourd}). On all four tasks, the FID of the D with $[x, \mathrm{BN}(x)]$ in this table was lower than that of each of the three runs of the D with the batch-statistics score, while the SR LR-PSNR was higher for the D with the batch-statistics score. However, the one run that we trained with the D with $[x, \mathrm{BN}(x)]$ at $256\times256$ had a much higher FID than our setup (\cref{sec:sr-more}). Since our setup at $256\times256$ applies R1 and R2, we also applied them at $64\times64$. The run with R1 and R2 had a lower inpainting FID than the three runs without them, but on SR its FID was higher and its LR-PSNR lower. Since the results improved on some tasks and worsened on others, we can say neither that applying R1 and R2 helps at $64\times64$ nor that it hurts.

\begin{figure*}[t]
  \centering
  \includegraphics[width=\linewidth]{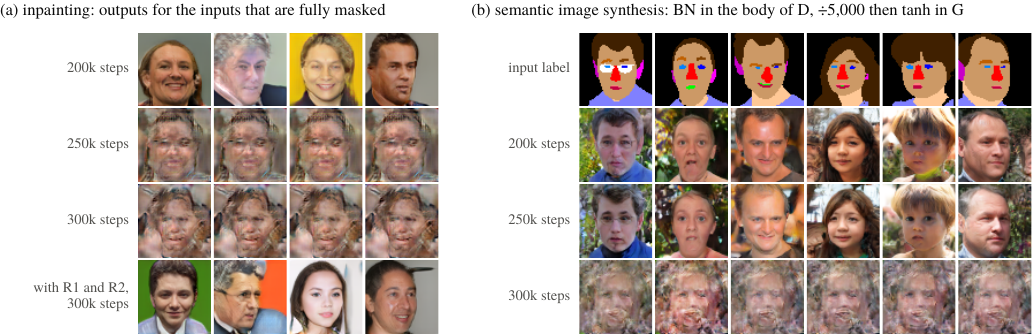}
  \caption{Two cases at $64\times64$ in which a configuration with which training succeeded began, late in training, to produce nearly the same smeared image regardless of the input or $z$. (a) All four columns show the same input, with only the $z$ given to G changed. The top three rows are from the same run as the inpainting outputs in \cref{fig:fourgrid}, with the same $z$ within each column, and the fourth row shows four outputs, with newly drawn $z$, of a run with the same settings and R1 and R2 applied. (b) Outputs of run 1 of the last configuration in \cref{tab:fourseeds} for six inputs; every row uses the same six inputs. The six inputs were chosen, among the 144 inputs set aside to monitor the outputs during training, as those whose outputs at 300k steps agree least with the input labels (lowest mean intersection over union, mIoU), in that order.}
  \label{fig:fourfail}
\end{figure*}

\subsection{Outputs for randomly drawn inputs}
\label{sec:four-grid}

\Cref{fig:fourgrid} shows the outputs of the runs of \MainFig{fig:four} for randomly drawn inputs.

\subsection{Failure cases}
\label{sec:four-fail}

Even among the configurations of \MainTab{tab:four} that were trained up to 300k steps without diverging, some runs began, late in training, to produce nearly the same smeared image every time for some inputs (\cref{fig:fourfail}; neither of the two such runs in the figure did so at 200k steps). For these configurations and the runs of \cref{tab:fourd}, we compared the outputs at 300k steps for the 144 inputs (one $12\times12$ grid) that were drawn at random at the start to monitor the outputs during training. Such images appeared in the following two cases.

One is inpainting with fully masked inputs (\cref{fig:fourfail}(a)). About 4.5\% of the masks used for training (\cref{sec:impl-data}) cover the whole image in this way, and G then has to generate a face from $z$ alone, with no part of the image left. The smeared images appeared only for such inputs, and in no run for partially masked inputs. In the run with R1 and R2 applied, they did not appear even for the fully masked inputs.

The other is the configuration with BN in the body and G's output divided and then bounded with tanh, on semantic image synthesis (\cref{fig:fourfail}(b)). The smeared images appeared in all three runs of this configuration trained with different seeds (runs 1, 2, and 3 of \cref{tab:fourseeds}), with 12, 12, and 4 smeared images out of the 144, respectively. They did not appear in the other configurations of semantic image synthesis.

%% file: tables/en/tabC_seeds.tex
\begin{tabular}{@{}llccccccc@{}}
\toprule
 & & & unconditional & \multicolumn{2}{c}{SR} & \multicolumn{2}{c}{semantic image synthesis} & inpainting \\
\cmidrule(lr){4-4}\cmidrule(lr){5-6}\cmidrule(lr){7-8}\cmidrule(lr){9-9}
D & Output constraint & Run & FID $\downarrow$ & FID $\downarrow$ & LR-PSNR $\uparrow$ & FID $\downarrow$ & Label consistency $\uparrow$ & FID $\downarrow$ \\
\midrule
\multirow{4}{*}{no normalization} & \multirow{4}{*}{none} & 1 & 15.20 & 36.94 & 46.07 & 9.90 & 97.0\% & 6.82 \\
 & & 2 & 15.60 & 39.77$^{\ast}$ & 39.77$^{\ast}$ & 9.15 & 97.2\% & 7.04 \\
 & & 3 & 14.57 & 29.51 & 50.05 & 10.20 & 97.2\% & 7.12 \\
 & & mean (main paper) & 15.12 & 35.41 & 45.29 & 9.75 & 97.1\% & 6.99 \\
\addlinespace[3pt]
\multirow{4}{*}{no normalization, minibatch std} & \multirow{4}{*}{none} & 1 & -- & 41.33 & 40.25 & -- & -- & -- \\
 & & 2 & -- & 26.17 & 50.38 & -- & -- & -- \\
 & & 3 & -- & 30.39 & 49.61 & -- & -- & -- \\
 & & mean (main paper) & -- & 32.63 & 46.75 & -- & -- & -- \\
\addlinespace[3pt]
\multirow{4}{*}{\begin{tabular}[c]{@{}l@{}}no normalization, separate score\\from batch statistics\end{tabular}} & \multirow{4}{*}{none} & 1 & 10.53 & 9.70 & 54.21 & 10.04 & 94.7\% & 6.98 \\
 & & 2 & 11.35 & 9.94 & 54.12 & 11.03 & 95.0\% & 6.67 \\
 & & 3 & 10.69 & 8.95 & 53.94 & 10.84 & 94.8\% & 7.35 \\
 & & mean (main paper) & 10.86 & 9.53 & 54.09 & 10.64 & 94.8\% & 7.00 \\
\midrule
\multirow{4}{*}{no normalization} & \multirow{4}{*}{$\div$5{,}000} & 1 & 13.38 & 10.03 & 52.93 & 10.14 & 95.6\% & 8.21 \\
 & & 2 & 13.77 & 9.95 & 52.75 & 9.55 & 95.5\% & 7.61 \\
 & & 3 & 14.05 & 9.48 & 52.88 & 9.83 & 95.4\% & 8.67 \\
 & & mean (main paper) & 13.73 & 9.82 & 52.85 & 9.84 & 95.5\% & 8.16 \\
\addlinespace[3pt]
\multirow{4}{*}{BN in the body} & \multirow{4}{*}{$\div$5{,}000, tanh} & 1 & 8.11 & 9.65 & 49.47 & 12.62 & 95.0\% & 6.95 \\
 & & 2 & 8.52 & 10.47 & 49.51 & 13.61 & 94.7\% & 7.35 \\
 & & 3 & 8.43 & 8.90 & 52.30 & 10.05 & 96.5\% & 7.49 \\
 & & mean (main paper) & 8.35 & 9.67 & 50.43 & 12.09 & 95.4\% & 7.26 \\
\bottomrule
\end{tabular}

%% file: tables/en/tabC_dconfig.tex
\begin{tabular}{@{}lcccccc@{}}
\toprule
 & unconditional & \multicolumn{2}{c}{SR} & \multicolumn{2}{c}{semantic image synthesis} & inpainting \\
\cmidrule(lr){2-2}\cmidrule(lr){3-4}\cmidrule(lr){5-6}\cmidrule(lr){7-7}
D & FID $\downarrow$ & FID $\downarrow$ & LR-PSNR $\uparrow$ & FID $\downarrow$ & Label consistency $\uparrow$ & FID $\downarrow$ \\
\midrule
\multicolumn{7}{@{}l}{Reference: two rows of \MainTab{tab:four} (mean of three seeds)} \\
\addlinespace[2pt]
no normalization & 15.12 & 35.41 & 45.29 & 9.75 & 97.1\% & 6.99 \\
\begin{tabular}[c]{@{}l@{}}no normalization, separate score\\from batch statistics\end{tabular} & 10.86 & 9.53 & 54.09 & 10.64 & 94.8\% & 7.00 \\
\midrule
\multicolumn{7}{@{}l}{The two D variants that the main paper reports only for SR, on all four tasks (values without $^{\dagger}$ are from one seed)} \\
\addlinespace[2pt]
no normalization, minibatch std & 11.29 & 32.63$^{\dagger}$ & 46.75$^{\dagger}$ & 9.81 & 95.9\% & 6.61 \\
$x \to [x, \mathrm{BN}(x)]$ after conv4 & 10.04 & 7.81$^{\dagger}$ & 53.44 & 8.31 & 96.4\% & 5.87 \\
\hspace*{1em}same setting, another seed & -- & 8.44 & 53.20 & -- & -- & -- \\
\midrule
\multicolumn{7}{@{}l}{D with the batch-statistics score, with R1 and R2 (strength 50, every 16 steps, one seed)} \\
\addlinespace[2pt]
with R1 and R2 & 11.00 & 10.92 & 51.41 & 10.47 & 95.5\% & 5.89 \\
\bottomrule
\end{tabular}

%% file: en/D_condition.tex
\SupClearPage
\section{Does G follow the input LR? Additional results}
\label{sec:supp-cond}

\begin{table*}[t]
\caption{The $64\times64$ values below \MainFig{fig:cond} listed per seed. For each fraction, runs 1, 2, and 3 are three runs trained separately with different seeds, so values in the same row but under different fractions come from different runs. The values are at 300k steps. The ``mean (main paper)'' row repeats the values of the main paper (the LPIPS values are in the text of \MainSec{sec:cond}), which are means computed from the values before rounding. The outputs in \MainFig{fig:cond} are those of run 3 for each fraction.}
\label{tab:condseeds}
\centering
\footnotesize
\setlength{\tabcolsep}{5pt}
\input{tables/en/tabD_condseeds}
\end{table*}

\begin{figure*}[t]
  \centering
  \includegraphics[width=\linewidth]{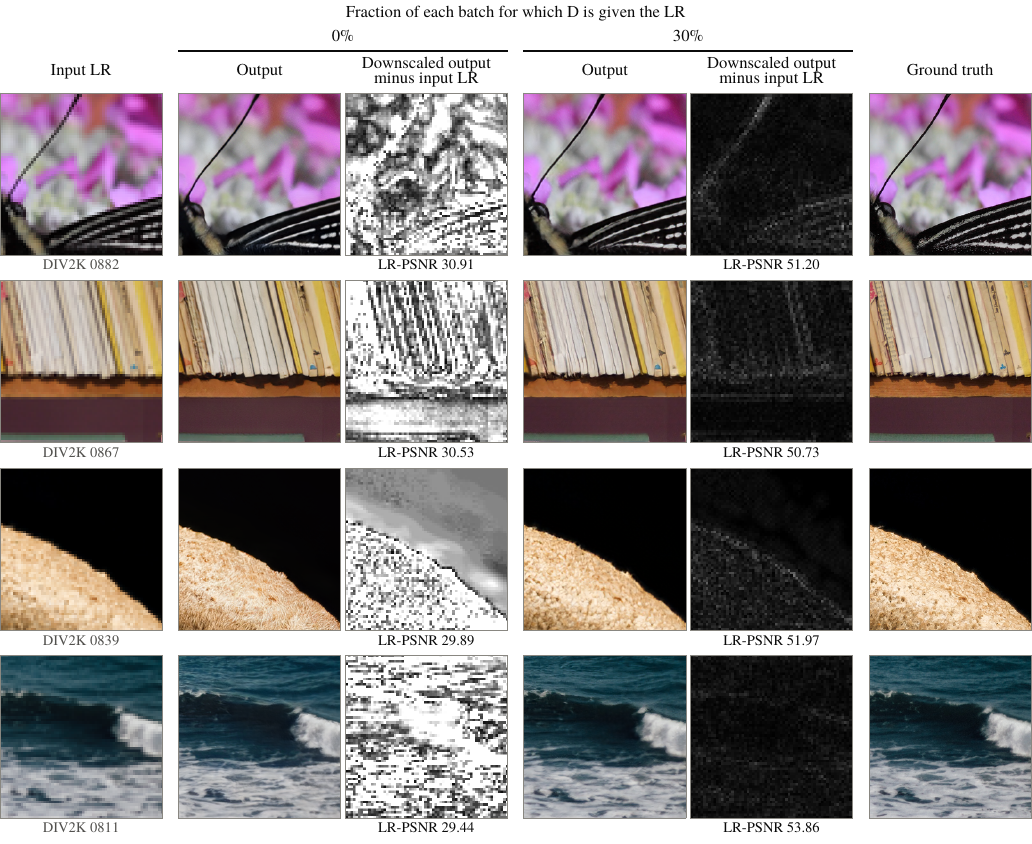}
  \caption{Outputs at 300k steps for four regions from the DIV2K validation images, from the two runs that gave the $256\times256$ values below \MainFig{fig:cond}. The two runs use our setup for $256\times256$ SR and differ only in the fraction of images in each batch for which D is given the input LR (0\% and 30\%); each has one seed. The 30\% run is the same run as our setup in \MainTab{tab:sr256} (the values in that table are at 1M steps). The difference images are drawn in the same way as the insets of \MainFig{fig:cond}; darker means more consistent with the input. The LR-PSNR is measured on the region shown.}
  \label{fig:cond256}
\end{figure*}

\subsection{Per-seed values at $64\times64$}
\label{sec:cond-seeds}

The main paper states that the orderings of the three fractions in LR-PSNR, FID, and LPIPS held for all three seeds (\MainSec{sec:cond}). \Cref{tab:condseeds} lists these values. For all three metrics, the ordering is not reversed for any pair of runs taken from two different fractions.

\subsection{Outputs of the $256\times256$ run in which D is not given the LR}
\label{sec:cond-256}

\MainFigCap{fig:cond} reports the two $256\times256$ runs only as numbers, so \cref{fig:cond256} shows their outputs. As the main paper observed for the $64\times64$ outputs, the outputs of both runs appear to follow the input to the eye, but when they are downscaled by 4 and compared with the input LR, the outputs of the 0\% run deviate over wide areas, while for the 30\% run the difference is much smaller.

%% file: tables/en/tabD_condseeds.tex
\begin{tabular}{@{}lccccccccc@{}}
\toprule
 & \multicolumn{3}{c}{LR-PSNR $\uparrow$} & \multicolumn{3}{c}{FID $\downarrow$} & \multicolumn{3}{c}{LPIPS $\downarrow$} \\
\cmidrule(lr){2-4}\cmidrule(lr){5-7}\cmidrule(l){8-10}
Fraction of each batch for which D is given the LR & 0\% & 30\% & 100\% & 0\% & 30\% & 100\% & 0\% & 30\% & 100\% \\
\midrule
run 1 & 31.20 & 52.93 & 55.52 & 7.52 & 10.03 & 12.79 & 0.0497 & 0.0420 & 0.0422 \\
run 2 & 31.39 & 52.75 & 55.72 & 7.61 & 9.95 & 12.28 & 0.0495 & 0.0419 & 0.0423 \\
run 3 & 31.05 & 52.88 & 55.59 & 7.26 & 9.48 & 11.44 & 0.0498 & 0.0415 & 0.0426 \\
\addlinespace[2pt]
mean (main paper) & 31.21 & 52.85 & 55.61 & 7.47 & 9.82 & 12.17 & 0.0497 & 0.0418 & 0.0423 \\
\bottomrule
\end{tabular}

%% file: en/E_sr256.tex
\SupClearPage
\section{Natural-image SR at $256\times256$: additional results}
\label{sec:sr}

\begin{figure*}[t]
  \centering
  \includegraphics[width=\linewidth]{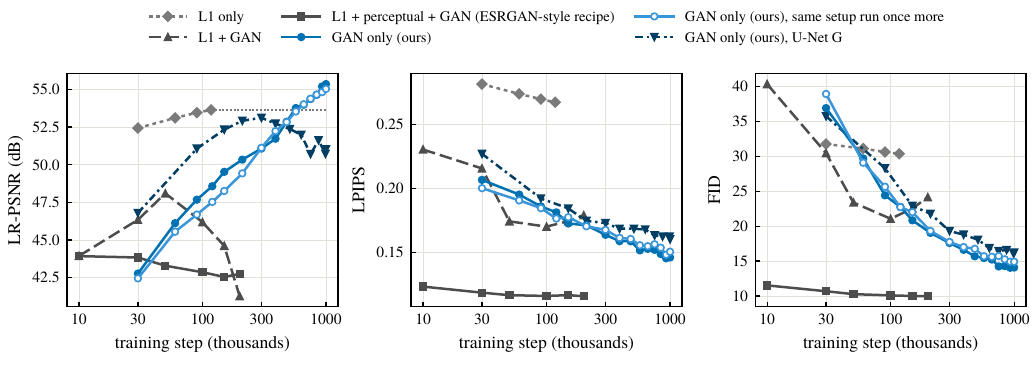}
  \caption{Values across training steps for the five runs of \MainTab{tab:sr256} and for the run trained once more, after the main paper was submitted, with the same settings as our setup. The measurement is the same as in \MainTab{tab:sr256} (\cref{sec:impl-eval}), and each line has one seed. The steps of ``L1 + GAN'' and the ESRGAN-style recipe are counted after starting from the G trained with L1 alone. The thin dotted line in the LR-PSNR panel extends the value of the last checkpoint of the L1-only G (about 120k steps) to the right.}
  \label{fig:srsteps}
\end{figure*}

\subsection{Values per image, per step, and for a run trained once more}
\label{sec:sr-steps}

\begin{figure}[!htb]
  \centering
  \includegraphics[width=\linewidth]{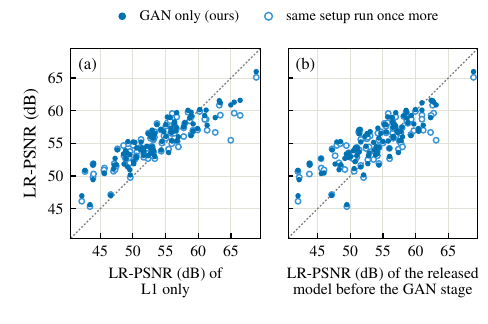}
  \caption{LR-PSNR for each of the 100 DIV2K validation images. The vertical axis is the value at 1M steps of our setup in \MainTab{tab:sr256} and of the run trained once more with the same settings after the main paper was submitted. The horizontal axis is the value of (a) the L1-only G of \MainTab{tab:sr256} and (b) the model that the ESRGAN authors released as the G before the GAN stage (\cref{sec:sr-esrgan}). Points above the dotted line are images on which the run on the vertical axis has the higher LR-PSNR.}
  \label{fig:perimage}
\end{figure}

Per image, our setup had a higher LR-PSNR than the L1-only G on 76 of the 100 DIV2K validation images, and the median of the per-image differences was 1.72 dB in favor of our setup (\cref{fig:perimage}(a)). On the image where it trailed most, it was 4.82 dB lower.

We also measured the runs of \MainTab{tab:sr256} across training steps (\cref{fig:srsteps}). The LR-PSNR of our setup with the RRDB G rose at every step we measured, and by 570k steps it had exceeded the value of the L1-only G. The LR-PSNR of the L1-only G was also still rising slightly up to its last checkpoint, and we did not measure its value with longer training (how the amount of training was set and the values of the released models with a larger G are in \cref{sec:sr-esrgan}).

To see whether the result is the same with a different seed, after the main paper was submitted we trained our setup once more from scratch for 1M steps with the same settings. This run also had a higher LR-PSNR than the L1-only G on 76 of the 100 images (\cref{fig:perimage}(a); it is a coincidence that the number of images is the same as for the run in the main paper), and its other metrics were also close to those of the run in the main paper (upper group of \cref{tab:srmore}).

\begin{table*}[t]
\caption{The G's that we trained and the G's that the ESRGAN authors trained and released~\cite{esrgan}, measured on the 100 DIV2K validation images with the same evaluation code as for \MainTab{tab:sr256}. The G's of the authors differ from ours not only in size but also in the training settings. The LPIPS column uses AlexNet, as in the main paper, and the LPIPS (VGG) column is added here and is not in \MainTab{tab:sr256}.}
\label{tab:srpublic}
\centering
\footnotesize
\setlength{\tabcolsep}{5pt}
\input{tables/en/tabE_public}

\vspace{3pt}
\parbox{0.86\linewidth}{\footnotesize\raggedright
$^{\ast}$The runs of \MainTab{tab:sr256} (one seed; the steps are in \cref{tab:train}). The values other than LPIPS (VGG) are copied from the main paper.}
\end{table*}

\begin{table*}[t]
\caption{Our setup, the same setup run once more, and two runs of our setup without the batch-statistics score, measured at the same steps. The last row removes the score and, in addition, replaces the $x$ after the last conv of D with $[x, \mathrm{BN}(x)]$, as in \cref{tab:fourd} at $64\times64$. The measurement is the same as in \MainTab{tab:sr256}, and each row has one seed. The three runs other than our setup were run after the main paper was submitted. Our setup at 300k steps is the checkpoint whose LR-PSNR and FID are given in \MainFig{fig:cond}. The LPIPS and LPIPS (VGG) columns are as in \cref{tab:srpublic}.}
\label{tab:srmore}
\centering
\footnotesize
\setlength{\tabcolsep}{5pt}
\input{tables/en/tabE_more}

\vspace{3pt}
\parbox{0.72\linewidth}{\footnotesize\raggedright
$^{\ast}$The run of \MainTab{tab:sr256}. The values other than LPIPS (VGG) are copied from the main paper.}
\end{table*}

\subsection{Amount of training of the compared runs, and the released models}
\label{sec:sr-esrgan}

The amount of training of the three runs compared with our setup in \MainTab{tab:sr256} (``L1 only'', ``L1 + GAN'', and the ESRGAN-style recipe) was set by converting that of the public ESRGAN implementation (\cref{sec:impl-train}) to our settings. That implementation trains on $128\times128$ crops with a batch of 16, for 1M steps in the L1 stage and 400k steps in the GAN stage. We trained on $256\times256$ crops with a batch of 32, so each step saw 8 times as many pixels, and the equivalent amount is 125k steps for the L1 stage and 50k steps for the GAN stage. The L1-only G was trained for about 120k steps, and ``L1 + GAN'' and the ESRGAN-style recipe started from that G and were trained for 200k steps, four times the equivalent amount for the GAN stage (\cref{tab:train}). Over these steps, the LPIPS and FID of the ESRGAN-style recipe hardly changed after 50k steps, and the LR-PSNR of ``L1 + GAN'' rose until 50k steps and then fell (\cref{fig:srsteps}).

All the runs of \MainTab{tab:sr256} except the one with the U-Net G use a G in which the RRDBs of ESRGAN are reduced from 23 to 6 (\cref{sec:impl-g}). We therefore also measured, with the same evaluation code, the two models that the ESRGAN authors themselves trained with the 23-RRDB G and released~\cite{esrgan}, and placed them side by side with ours (\cref{tab:srpublic}). One is the ESRGAN weights (\mbox{ESRGAN}\_\allowbreak SRx4\_\allowbreak DF2KOST\_\allowbreak official), and the other is the G before the GAN stage (\mbox{ESRGAN}\_\allowbreak PSNR\_\allowbreak SRx4\_\allowbreak DF2K\_\allowbreak official). The ESRGAN-style recipe and the L1-only G that we trained ourselves had values close to those of the corresponding released models, even though the G that we trained has only about a quarter as many parameters as that of the released models. This means that, for these two recipes of \MainTab{tab:sr256}, the G's that we trained reached a level comparable to the released models. The LR-PSNR of our setup was also higher than that of either released model.

\begin{figure*}[t]
  \centering
  \includegraphics[width=\linewidth]{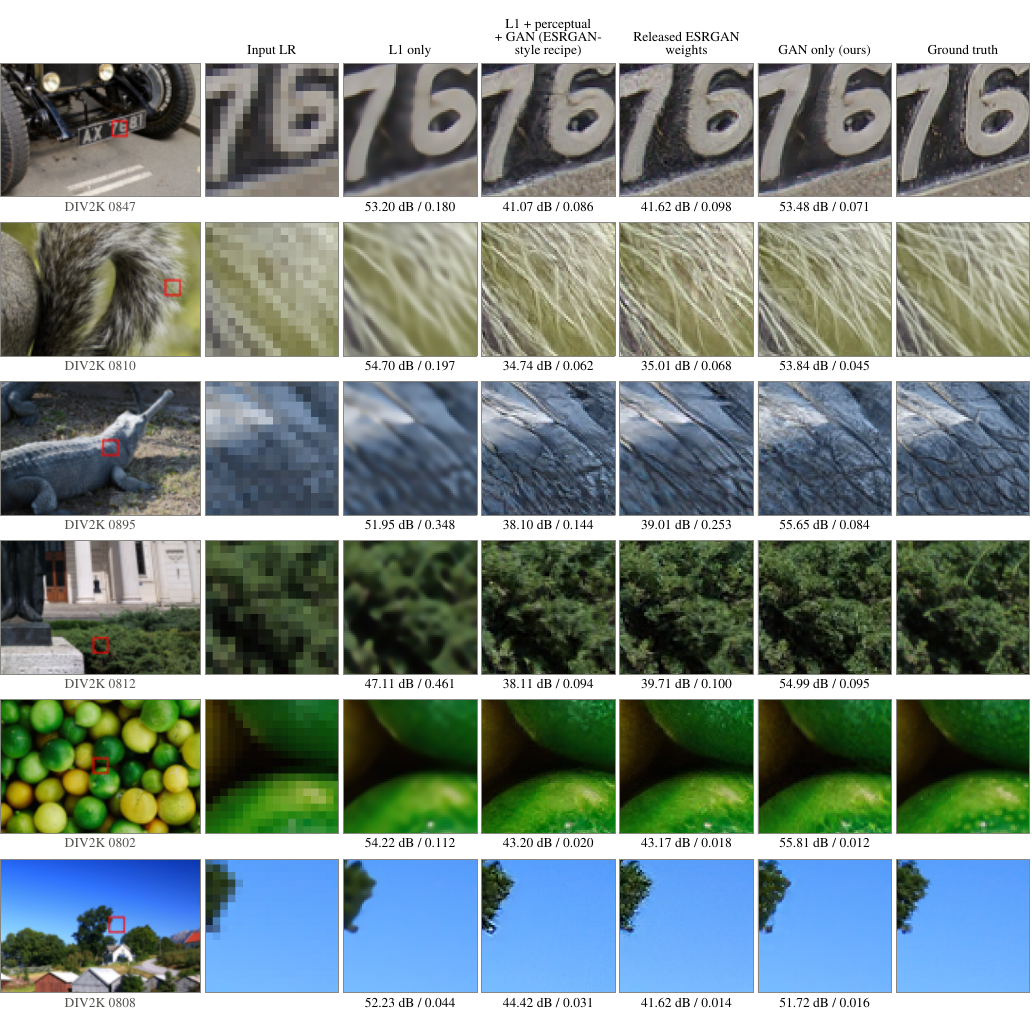}
  \caption{$4\times$ SR outputs for DIV2K validation images, with the recipes side by side. The red box ($72\times72$ pixels) in the image on the left is shown enlarged on the right, at the same enlargement as in \MainFig{fig:sr256}. Only the ``Released ESRGAN weights'' column shows the outputs of the model released by the ESRGAN authors (\cref{sec:sr-esrgan}); the columns of the other recipes show the outputs of the runs of \MainTab{tab:sr256}. The two numbers below each output are the LR-PSNR and LPIPS of the enlarged region. We selected the six regions; the averages over the 100 validation images are in \MainTab{tab:sr256}.}
  \label{fig:srsamples}
\end{figure*}

\begin{figure*}[t]
  \centering
  \includegraphics[width=\linewidth]{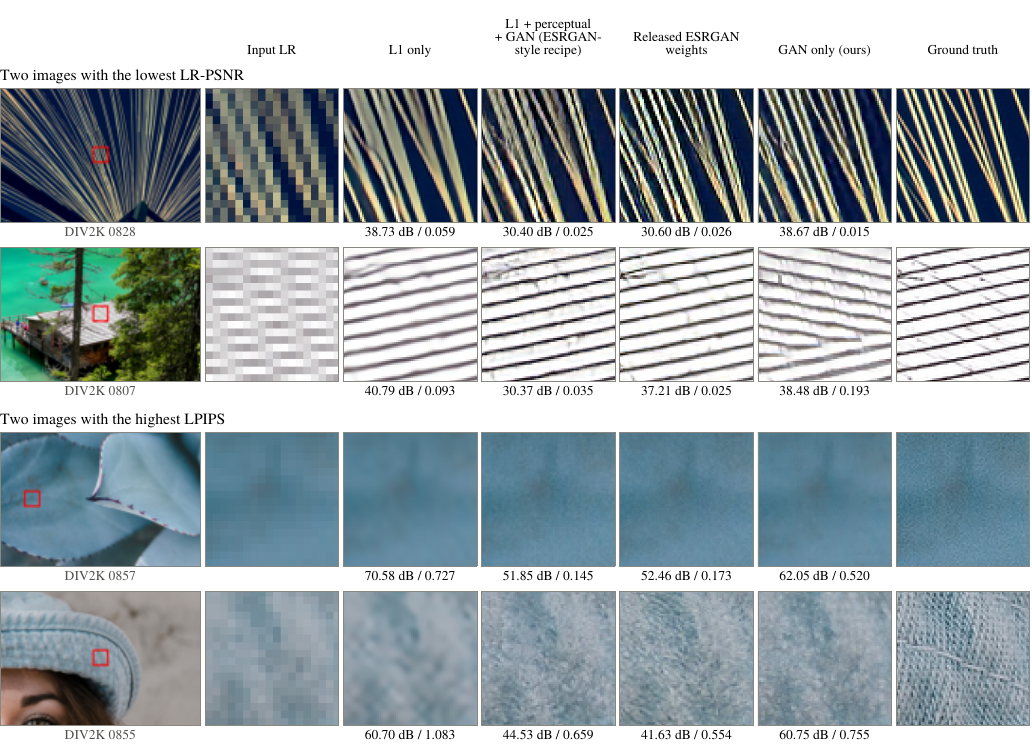}
  \caption{The images on which the metrics of our setup are worst. We measured our setup of \MainTab{tab:sr256} on whole images to choose the four images, and within each of them we enlarge the region where the metric used to choose that image is worst. The layout and the columns are the same as in \cref{fig:srsamples}, and the two numbers below each output are the LR-PSNR and LPIPS of the enlarged region.}
  \label{fig:srworst}
\end{figure*}

\subsection{Two runs with a modified D}
\label{sec:sr-more}

The D of our setup outputs, in addition to the per-image score, a separate score computed from batch statistics (\cref{sec:impl-d}). To see what happens at $256\times256$ without this score, after the main paper was submitted we trained, up to 300k steps, a run with only this score removed and compared it with our setup at the same step (lower group of \cref{tab:srmore}). The LR-PSNR was similar to that of our setup, so the consistency with the input did not change, but PSNR and the perceptual quality metrics all worsened and, as in $64\times64$ SR (\MainTab{tab:four}), the FID more than doubled. This comparison removes only this score, so the effect of R1 and R2 is not addressed here (\MainSec{sec:conclusion}).

At $64\times64$, the D that has $[x, \mathrm{BN}(x)]$ instead of this score had a lower FID than the D that outputs this score (\cref{tab:fourd}). To see whether this also holds at $256\times256$, we trained, under the same conditions, a run whose D has the score removed and $[x, \mathrm{BN}(x)]$ added (last row of \cref{tab:srmore}). Here, even with $[x, \mathrm{BN}(x)]$, all six metrics were similar to those of the run with only the score removed (the row just above in the table). We could not isolate why the result differs from that at $64\times64$. The runs at the two resolutions differ in the data and in G, and also in whether R1 and R2 are applied.

\subsection{Additional outputs and the images with the worst metrics}
\label{sec:sr-outputs}

In addition to \MainFig{fig:teaser} and Fig.~\mainref{fig:sr256}, we show the outputs for six regions with different content (\cref{fig:srsamples}). To also show where our setup does worst, we show the two images with the worst LR-PSNR and the two with the worst LPIPS (\cref{fig:srworst}).

%% file: tables/en/tabE_public.tex
\begin{tabular}{@{}llccccccc@{}}
\toprule
Loss used to train G & Trained by & \shortstack{RRDBs in G\\(parameters)} & LR-PSNR $\uparrow$ & PSNR $\uparrow$ & LPIPS $\downarrow$ & \shortstack{LPIPS\\(VGG) $\downarrow$} & DISTS $\downarrow$ & FID $\downarrow$ \\
\midrule
L1 only & us$^{\ast}$ & 6 (4.47M) & 53.64 & 30.55 & 0.2674 & 0.2950 & 0.1394 & 30.35 \\
 & the ESRGAN authors & 23 (16.70M) & 53.98 & 30.93 & 0.2535 & 0.2866 & 0.1339 & 29.98 \\
\addlinespace[3pt]
L1 + perceptual + GAN & us$^{\ast}$ & 6 (4.47M) & 42.75 & 27.99 & 0.1155 & 0.2274 & 0.0605 & 9.97 \\
(ESRGAN-style recipe) & the ESRGAN authors & 23 (16.70M) & 42.78 & 28.20 & 0.1154 & 0.2214 & 0.0594 & 9.38 \\
\addlinespace[3pt]
GAN only (ours) & us$^{\ast}$ & 6 (4.47M) & 55.35 & 27.95 & 0.1459 & 0.2646 & 0.0803 & 14.09 \\
\bottomrule
\end{tabular}

%% file: tables/en/tabE_more.tex
\begin{tabular}{@{}lcccccc@{}}
\toprule
 & LR-PSNR $\uparrow$ & PSNR $\uparrow$ & LPIPS $\downarrow$ & LPIPS (VGG) $\downarrow$ & DISTS $\downarrow$ & FID $\downarrow$ \\
\midrule
\multicolumn{7}{@{}l}{1M steps} \\
\hspace*{1em}GAN only (ours)$^{\ast}$ & 55.35 & 27.95 & 0.1459 & 0.2646 & 0.0803 & 14.09 \\
\hspace*{1em}Same setup run once more & 55.03 & 27.97 & 0.1504 & 0.2697 & 0.0828 & 14.92 \\
\midrule
\multicolumn{7}{@{}l}{300k steps} \\
\hspace*{1em}GAN only (ours) & 51.07 & 28.04 & 0.1636 & 0.2841 & 0.0957 & 17.59 \\
\hspace*{1em}Same setup run once more & 51.12 & 27.88 & 0.1675 & 0.2876 & 0.0965 & 17.74 \\
\hspace*{1em}Without the batch-statistics score & 51.39 & 26.92 & 0.2112 & 0.3449 & 0.1326 & 36.60 \\
\hspace*{1em}Without the batch-statistics score, with $[x, \mathrm{BN}(x)]$ in D & 51.60 & 26.86 & 0.2141 & 0.3520 & 0.1371 & 37.97 \\
\bottomrule
\end{tabular}